\pdfoutput=1
\ifdefined\pdfminorversion
\fi
\documentclass{article}
\usepackage{microtype}
\usepackage{graphicx}
\usepackage{booktabs}
\usepackage{multirow}
\usepackage[hyperfootnotes=false]{hyperref}
\usepackage{stans-preprint}
\usepackage{amsmath,amssymb,amsthm}

\theoremstyle{plain}
\newtheorem{proposition}{Proposition}
\theoremstyle{definition}
\newtheorem{definition}{Definition}

\runningtitle{Sampling by Target-Neighborhood Sensitivity for Accelerated Implicit Neural Representations}

\hypersetup{
  pdfauthor={Wei Zuo, Bingyang Cheng, Chen Zhang, Zhongtao Chen, Shuai Wang, Yik-Chung Wu},
  pdfsubject={Preprint},
  pdfkeywords={Implicit neural representations, coordinate sampling, neural fields}
}
\newcommand{\preprintauthor}[3]{\mbox{\href{https://openreview.net/profile?id=~#2}{\textcolor{black}{\textit{#1}}}\textsuperscript{#3}}}

\begin{document}

\twocolumn[
  \preprinttitle{Sampling by Target-Neighborhood Sensitivity\texorpdfstring{\\}{ }for Accelerated Implicit Neural Representations}

  \begin{preprintauthors}
    \preprintauthor{Wei Zuo}{Wei_Zuo4}{1},\quad
    \preprintauthor{Bingyang Cheng}{Bingyang_Cheng1}{1},\quad
    \preprintauthor{Chen Zhang}{Chen_Zhang13}{1},\quad
    \preprintauthor{Zhongtao Chen}{Zhongtao_Chen2}{1},\quad
    \preprintauthor{Shuai Wang}{Shuai_Wang14}{2,\textdagger},\quad
    \preprintauthor{Yik-Chung Wu}{Yik-Chung_WU1}{1,\textdagger}\par
    \smallskip
    \textsuperscript{1}\,The University of Hong Kong\\
    \textsuperscript{2}\,Shenzhen Institutes of Advanced Technology, Chinese Academy of Sciences
  \end{preprintauthors}
  \vskip 0.15in
]

\begingroup
  \renewcommand{\thefootnote}{}
  \footnotetext{\,\(\mathrm{Project\ Page}\): \href{https://github.com/UUwei-zuo/STaNS-INR}{\mbox{\textrm{https://github.com/UUwei-zuo/STaNS-INR}}}}
  \renewcommand{\thefootnote}{\textdagger}
  \footnotetext{\,Corresponding authors: Shuai Wang
    (\href{mailto:s.wang@siat.ac.cn}{\textcolor{black}{s.wang@siat.ac.cn}}) and
    Yik-Chung~Wu (\href{mailto:ycwu@eee.hku.hk}{\textcolor{black}{ycwu@eee.hku.hk}})}
\endgroup

\begin{abstract}
Implicit Neural Representations (INRs) learn underlying continuous target functions from discrete observations, but full-coordinate training is typically time-intensive.
To this end, we introduce Sampling by Target-Neighborhood Sensitivity (STaNS), a lightweight strategy that dynamically samples an informative coordinate subset for accelerated INR training.
Our key insight is simple: \emph{we view each observed coordinate as a target-neighborhood (TaN) representative of the underlying continuous target function}.
To characterize the local informativeness of a representative, we define \emph{TaN mismatch} as the discrepancy between the current INR prediction anchored at that coordinate and target values at locally offset coordinates.
We then define \emph{TaN sensitivity} as the worst first-order growth of this mismatch as the offset becomes infinitesimal, capturing how rapidly the anchored prediction loses consistency with the local target behavior.
During INR training, STaNS dynamically updates coordinate-wise \emph{TaN scores} derived from the closed-form \emph{TaN sensitivity} for probabilistic sampling, prioritizing informative coordinates to accelerate training.
Validated across audio, image, shape, and neural radiance field (NeRF) reconstruction tasks, STaNS establishes state-of-the-art INR acceleration, reducing time-to-quality by up to $23.41\%$ over existing samplers and delivering up to $3.74\times$ speedup over full-coordinate training.
\end{abstract}

\section{Introduction}

Implicit Neural Representations (INRs) leverage Multilayer Perceptrons (MLPs) to parameterize diverse signals as continuous coordinate-based functions~\citep{sitzmann2020implicit}, with discrete observations providing supervision for the underlying continuous target function~\citep{xu2022signal}.
This continuous coordinate-to-value representation can be applied to various signal modalities, including audio~\citep{su2022inras}, images~\citep{mehta2021modulated}, and shapes~\citep{park2019deepsdf}, enabling evaluation at arbitrary coordinates for applications such as signal compression~\citep{strumpler2022implicit}, computational physics~\citep{shen2025peinr}, and novel view synthesis~\citep{mildenhall2021nerf}.

However, efficient INR training remains challenging.
As high-resolution signals contain large numbers of observations (e.g., $250{,}000$ for a $500\times500$ image), several acceleration paradigms have been studied to reduce fitting cost, each introducing trade-offs:
decomposition-based methods~\citep{liu2023partition,yang2023tinc} divide the domain into local representations, while increasing complexity;
explicit representation methods~\citep{chen2022tensorf,muller2022instant} use trainable explicit structures, trading memory for efficiency;
and meta-learning methods~\citep{tancik2021learned,chen2022transformers} learn initializations or generate INR weights, but rely on representative meta-training data.

In contrast, sampling-based methods provide a lightweight alternative by sampling a small coordinate subset at each iteration for efficient training, without modifying the INR architecture or requiring external data~\citep{zhang2025evos}.
As coordinates contribute unequally to optimization progress~\citep{katharopoulos2018not} and their utility evolves with the INR state~\citep{zhang2024nonparametric}, subset sampling should be informative and dynamic.
Existing methods select coordinates based on reconstruction error, frequency cues, or functional influence~\citep{kheradmand2024accelerating, zhang2025expansive, zhang2026ntk}.
Although these criteria capture different aspects of coordinate utility, they overlook the discrete-to-continuous nature of INR, in which each coordinate serves as an observational anchor for local target behaviors and its informativeness arises from behaviors not yet captured by the INR at the current optimization stage.

To address this limitation, we propose Sampling by Target-Neighborhood Sensitivity (STaNS), a lightweight INR training acceleration strategy that views each coordinate as a target-neighborhood (TaN) representative of the underlying continuous target function.
Under this view, \emph{TaN mismatch} measures the inconsistency between the current INR prediction anchored at an observed coordinate and target values at nearby coordinates, while \emph{TaN sensitivity} quantifies the worst first-order growth of this inconsistency under infinitesimal offsets.
The resulting closed-form \emph{TaN sensitivity} couples a target-neighborhood structure estimate computed once at initialization with the evolving INR state, enabling STaNS to dynamically update coordinate-wise \emph{TaN scores} and probabilistically sample informative coordinate subsets throughout training.
Across audio, image, shape, and neural radiance fields (NeRF) reconstruction, STaNS achieves consistent INR training acceleration across diverse backbones and metrics, reducing time-to-quality by up to $23.41\%$ over existing samplers and achieving up to $3.74\times$ speedup over full-coordinate training.
Ablation and sensitivity studies further validate the effectiveness of individual components and their coupling.
Our key contributions are:

\begin{itemize}
    \item We derive TaN sensitivity, a closed-form sampling criterion that couples local target structure with the evolving INR residual.
    \item We propose STaNS, an INR sampler that converts the closed-form TaN sensitivity into coordinate-wise TaN scores and selects informative coordinates for accelerated training.
    \item We validate STaNS on audio, image, shape, and NeRF reconstruction tasks, demonstrating state-of-the-art training acceleration across diverse INR backbones and evaluation metrics.
\end{itemize}

\section{Related Work}

\subsection{Implicit Neural Representations}

INRs model natural signals as continuous coordinate-based functions parameterized by neural networks~\citep{dupont2022data}, accommodating diverse signal modalities including audio~\citep{brunetto2025neraf}, shapes~\citep{gropp2020implicit}, images~\citep{mehta2021modulated}, scenes~\citep{barron2021mip}, and videos~\citep{chen2021nerv}.
Their continuous formulation enables evaluation at arbitrary coordinates, supporting various applications such as signal compression~\citep{pistilli2022signal, schwarz2023modality}, computational physics~\citep{smith2022physics, liu2025config}, inverse imaging~\citep{huang2023inverting, zhang2024cross}, image enhancement~\citep{yang2023implicit, chen2024bidirectional}, and novel view synthesis~\citep{verbin2024ref}.
Despite this expressivity, fitting INRs to high-resolution signals remains costly due to large observation sets, which necessitates acceleration strategies.

\subsection{Acceleration for INR Training}

Several paradigms have been explored for INR training acceleration.
Decomposition-based methods use regular blocks~\citep{liu2023partition}, learned regions~\citep{ben2024neural}, Voronoi cells~\citep{rebain2021derf}, or Laplacian-pyramid patches~\citep{saragadam2022miner}, while increasing representation complexity.
Explicit methods store signals in sparse voxels~\citep{liu2020neural}, point clouds~\citep{xu2022point}, tensors~\citep{chen2022tensorf}, or metric grids~\citep{wang2025metricgrids}, trading memory for efficiency.
Meta-learning methods learn transferable initializations~\citep{yang2025meta} or generate weights via hypernetworks~\citep{gu2025foundation}, but depend on representative meta-training distributions.
Other methods accelerate INR optimization via split architectures~\citep{liang2022coordx}, reparameterization~\citep{shi2024improved}, data transformation~\citep{seo2024search}, or normalization~\citep{cai2024batch}.
In contrast, sampling-based methods reduce per-iteration cost without modifying the INR architecture by sampling a small coordinate subset for efficient training based on reconstruction error~\citep{kheradmand2024accelerating}, edge or frequency cues~\citep{gai2023egra,zhang2025expansive}, evolutionary selection~\citep{zhang2025evos}, or functional influence~\citep{zhang2024nonparametric,zhang2026ntk}.
Yet these criteria overlook each coordinate’s role as an anchor for local target behaviors and how its informativeness arises from behaviors not yet captured by the evolving INR.

\section{Methodology}

\subsection{Problem Formulation}

Let $f^\star:\mathbb{R}^m\rightarrow\mathbb{R}^n$ denote the continuous function underlying a natural signal, observed through
$\mathcal{D}=\{(\mathbf{x}_i,\mathbf{y}_i)\}_{i=1}^{D}$,
where $\mathbf{x}_i$ is a coordinate and
$\mathbf{y}_i=f^\star(\mathbf{x}_i)$ is the observed value.
An INR approximates $f^\star$ with an MLP
$f_{\theta_t}:\mathbb{R}^m\rightarrow\mathbb{R}^n$
parameterized by $\theta_t$.
At iteration $t$, full-coordinate optimization with learning rate $\eta_t$ updates
\begin{equation}\label{eq:gd}
    \theta_{t+1}
    =
    \theta_t-\eta_t\nabla_{\theta_t}
    \frac{1}{D}\sum_{i=1}^{D}
    \mathcal{L}\!\left(f_{\theta_t}(\mathbf{x}_i),\mathbf{y}_i\right).
\end{equation}
where $\mathcal{L}:\mathbb{R}^n\times\mathbb{R}^n\rightarrow\mathbb{R}_{\ge 0}$ is a reconstruction loss.

To reduce fitting cost, sampling-based methods select an index subset
$\mathcal{B}_t\subset\{1,\ldots,D\}$ at iteration $t$ for training~\citep{zhang2026ntk}.
Under the discrete-to-continuous INR formulation, each observed coordinate anchors local behavior of $f^\star$, making its evolving informativeness critical for sampling.
This motivates modeling each observed coordinate as a target-neighborhood representative.

\subsection{Target-Neighborhood Mismatch and Sensitivity}

\begin{figure}[!t]
\centering
\includegraphics[width=\linewidth]{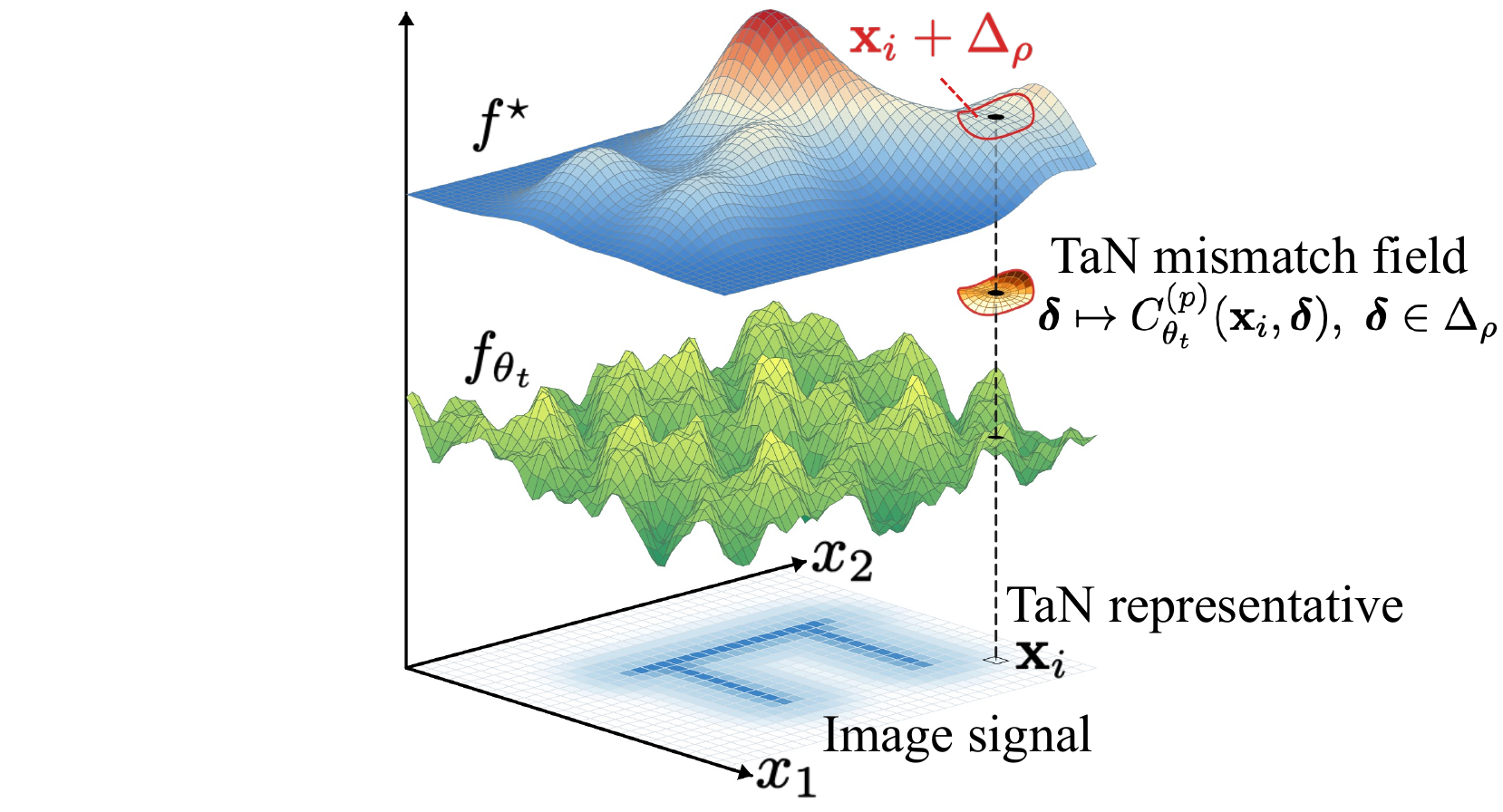}
\caption{Illustration of the target-neighborhood view.}
\label{fig:tan}
\end{figure}

We characterize a TaN representative by comparing its anchored INR prediction with neighboring target values.

\begin{definition}[TaN mismatch]\label{def:tan-mismatch}
Given an observed coordinate $\mathbf{x}_i$ and radius $\rho>0$, let
$\Delta_\rho:=
\{\boldsymbol{\delta}\in\mathbb{R}^m:
\|\boldsymbol{\delta}\|_2\le\rho\}$
denote the offsets defining its target neighborhood
$\mathbf{x}_i+\Delta_\rho$.
For $p\ge1$ and $\boldsymbol{\delta}\in\Delta_\rho$, the $p$-order TaN mismatch is
\begin{equation}
    C_{\theta_t}^{(p)}(\mathbf{x}_i,\boldsymbol{\delta})
    =
    \left\|
    f_{\theta_t}(\mathbf{x}_i)
    -
    f^\star(\mathbf{x}_i+\boldsymbol{\delta})
    \right\|_2^p .
\end{equation}
\end{definition}

As illustrated in Fig.~\ref{fig:tan}, each TaN representative
$\mathbf{x}_i$ induces the TaN mismatch field
$\boldsymbol{\delta}\mapsto
C_{\theta_t}^{(p)}(\mathbf{x}_i,\boldsymbol{\delta})$
over $\boldsymbol{\delta}\in\Delta_\rho$.
This is summarized by TaN sensitivity as follows.

\begin{definition}[TaN sensitivity]\label{def:tan-sensitivity}
The $p$-order TaN sensitivity of $\mathbf{x}_i$ is the worst-case first-order growth of its TaN mismatch field in the infinitesimal limit:
\begin{equation}
    S_{\theta_t}^{(p)}(\mathbf{x}_i)=\lim_{\rho\to0^+}\frac{\sup_{\boldsymbol{\delta}\in\Delta_\rho}\left[C_{\theta_t}^{(p)}(\mathbf{x}_i,\boldsymbol{\delta})-C_{\theta_t}^{(p)}(\mathbf{x}_i,\mathbf{0})\right]}{\rho}.
\end{equation}
\end{definition}

The following proposition establishes the closed-form expression for TaN sensitivity.

\begin{proposition}[Closed-form TaN sensitivity]\label{prop:closed-form-tan}
Let $\mathbf{r}_i^t=f_{\theta_t}(\mathbf{x}_i)-\mathbf{y}_i=f_{\theta_t}(\mathbf{x}_i)-f^\star(\mathbf{x}_i)$
denote the current residual at $\mathbf{x}_i$.
If $f^\star$ is differentiable in the neighborhood of $\mathbf{x}_i$ and $\mathbf{r}_i^t\neq\mathbf{0}$, then for any $p\ge1$,
\begin{equation}
    S_{\theta_t}^{(p)}(\mathbf{x}_i)
    =
    p\|\mathbf{r}_i^t\|_2^{p-2}
    \left\|
    J_{f^\star}(\mathbf{x}_i)^\top \mathbf{r}_i^t
    \right\|_2 .
\end{equation}
\end{proposition}

\begin{proof}
By Definition~\ref{def:tan-sensitivity}, TaN sensitivity is the worst-case first-order growth of $C_{\theta_t}^{(p)}(\mathbf{x}_i,\boldsymbol{\delta})$ as $\boldsymbol{\delta}\to\mathbf{0}$.
It therefore suffices to compute the first-order variation of the TaN mismatch with respect to $\boldsymbol{\delta}$.
Since $f^\star$ is differentiable around $\mathbf{x}_i$,
\begin{equation*}
    f^\star(\mathbf{x}_i+\boldsymbol{\delta})
    =
    f^\star(\mathbf{x}_i)
    +
    J_{f^\star}(\mathbf{x}_i)\boldsymbol{\delta}
    +
    \mathbf{o}(\|\boldsymbol{\delta}\|_2).
\end{equation*}
Substituting this into TaN mismatch gives
\begin{equation*}
    C_{\theta_t}^{(p)}(\mathbf{x}_i,\boldsymbol{\delta})
    =
    \left\|
    \mathbf{r}_i^t
    -
    J_{f^\star}(\mathbf{x}_i)\boldsymbol{\delta}
    +
    \mathbf{o}(\|\boldsymbol{\delta}\|_2)
    \right\|_2^p .
\end{equation*}
Let $g_i^t(\boldsymbol{\delta})=C_{\theta_t}^{(p)}(\mathbf{x}_i,\boldsymbol{\delta})$. Since $\mathbf{r}_i^t\neq\mathbf{0}$, $g_i^t$ is differentiable at $\boldsymbol{\delta}=\mathbf{0}$, and the chain rule yields
\begin{equation*}
    \nabla_{\boldsymbol{\delta}} g_i^t(\mathbf{0})
    =
    -p\|\mathbf{r}_i^t\|_2^{p-2}
    J_{f^\star}(\mathbf{x}_i)^\top \mathbf{r}_i^t .
\end{equation*}
Thus,
\begin{equation*}
    g_i^t(\boldsymbol{\delta})-g_i^t(\mathbf{0})
    =
    \nabla_{\boldsymbol{\delta}} g_i^t(\mathbf{0})^\top\boldsymbol{\delta}
    +
    o(\|\boldsymbol{\delta}\|_2).
\end{equation*}
Taking the supremum over $\boldsymbol{\delta}\in\Delta_\rho$ and using Euclidean norm duality yields
\begin{equation*}
    \sup_{\boldsymbol{\delta}\in\Delta_\rho}
    \left[
    g_i^t(\boldsymbol{\delta})-g_i^t(\mathbf{0})
    \right]
    =
    \rho
    \left\|
    \nabla_{\boldsymbol{\delta}} g_i^t(\mathbf{0})
    \right\|_2
    +
    o(\rho).
\end{equation*}
Dividing by $\rho$ and taking $\rho\to0^+$ gives the result.
\end{proof}

Notably, the signal-local Jacobian $J_{f^\star}(\mathbf{x}_i)$ is a static property of the underlying continuous target function $f^\star$ and is independent of the evolving INR parameters $\theta_t$.
Given $\{(\mathbf{x}_i,\mathbf{y}_i)\}_{i=1}^{D}$,
it can therefore be estimated once from neighboring observations at initialization and reused throughout training (see Appendix~\ref{app:jac} for estimation details).
Reusing this static estimate keeps TaN sensitivity evaluation lightweight, while the residual $\mathbf r_i^t$ captures the evolving INR state. Their coupling evaluates target-neighborhood variation in relation to the current reconstruction error, yielding an informative criterion for coordinate sampling (see Sec.~\ref{sec:sens} for component ablations).

\begin{figure*}[!t]
\centering
\includegraphics[width=0.8825\textwidth]{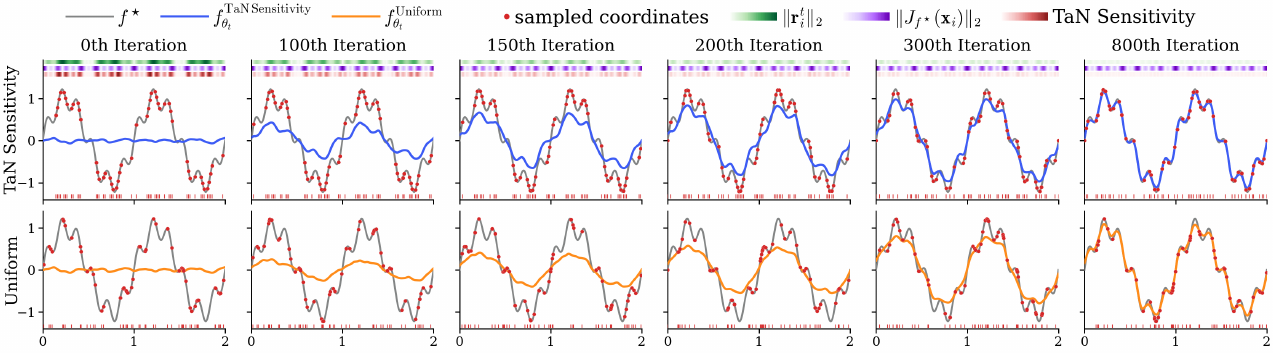}
\caption{Training snapshots on a toy signal, comparing top-$K$ TaN sensitivity and uniform random sampling.
Heat strips visualize the residual norm, signal-local Jacobian norm, and TaN sensitivity.}
\label{fig:tan_spectral_toy}
\end{figure*}

\subsection{A Spectral Interpretation of TaN Sensitivity}
\label{sec:spectral_analysis}

We further interpret TaN sensitivity via the spectral learning behavior of MLPs to characterize its informativeness for INR coordinate sampling.
Let $\widehat{\mathbf r}_i^t=\mathbf r_i^t/\|\mathbf r_i^t\|_2$ denote the normalized residual.
For $\mathbf r_i^t\neq\mathbf 0$, Proposition~\ref{prop:closed-form-tan} yields the equivalent form
\begin{equation}\label{eq:prop1}
S_{\theta_t}^{(p)}(\mathbf x_i)
=
p\|\mathbf r_i^t\|_2^{p-1}
\left\|
J_{f^\star}(\mathbf x_i)^\top
\widehat{\mathbf r}_i^t
\right\|_2.
\end{equation}

To expose the spectral role of the residual-projected signal-local Jacobian $J_{f^\star}(\mathbf x_i)^\top\widehat{\mathbf r}_i^t$, consider a target function admitting the Fourier representation $f^\star(\mathbf x)=\sum_{\boldsymbol\omega\in\mathbb Z^m}\mathbf a_{\boldsymbol\omega}e^{\mathrm i2\pi\boldsymbol\omega^\top\mathbf x}$, where $\mathbf a_{\boldsymbol\omega}$ denotes the vector-valued Fourier coefficient at frequency $\boldsymbol\omega$.
Substituting this representation into $J_{f^\star}(\mathbf x_i)^\top\widehat{\mathbf r}_i^t$ gives
\begin{equation}\label{eq:spectral_jacobian}
J_{f^\star}(\mathbf x_i)^\top \widehat{\mathbf r}_i^t
=
\sum_{\boldsymbol\omega\in\mathbb Z^m}
\mathrm i2\pi\boldsymbol\omega\,
\widehat{\mathbf r}_i^{t\top}\mathbf a_{\boldsymbol\omega}
e^{\mathrm i2\pi\boldsymbol\omega^\top\mathbf x_i}.
\end{equation}
Equation~\ref{eq:spectral_jacobian} shows that the signal-local Jacobian applies frequency-weighted scaling $\mathrm i2\pi\boldsymbol\omega$ to each residual-projected local Fourier mode $\widehat{\mathbf r}_i^{t\top}\mathbf a_{\boldsymbol\omega}e^{\mathrm i2\pi\boldsymbol\omega^\top\mathbf x_i}$ before mode synthesis at $\mathbf x_i$.
Consequently, TaN sensitivity couples the evolving INR reconstruction state with frequency-weighted target structures and tends to emphasize coordinates where residuals coincide with rapid local target variation.
TaN sensitivity's informativeness can be interpreted from a spectral-bias view, as MLPs tend to learn high-frequency components more slowly~\citep{xu2019training, rahaman2019spectral,tancik2020fourier,ramasinghe2022frequency, lee2024coordinate}.

To visualize this behavior, we consider a toy signal fitting task on $f^\star(x)=\sin(2\pi x)+0.25\sin(2\pi qx)$ over $x\in[0,2]$, where $q=6$ controls the high-frequency component.
We construct $D=500$ evenly spaced observations and train an MLP with normalized coordinate inputs using a sampled subset $|\mathcal{B}_t|=50$.
TaN sensitivity is computed with $p=2$.
In Figure~\ref{fig:tan_spectral_toy}, top-$K$ TaN sensitivity sampling concentrates samples where residuals coincide with rapid target variations, recovering the high-frequency component faster than uniform random sampling.
Notably, TaN sensitivity vanishes at coordinates where the signal-local Jacobian $J_{f^\star}$ is zero, e.g., at signal extrema, yet these coordinates can still be learned through the INR's shared parameterization as their nearby flanks are sampled~\citep{zhang2026ntk}.
The STaNS sampler further keeps them reachable (Sec.~\ref{sec:scoring}).

\begin{table*}[!t]
\centering
\caption{Quantitative results of image fitting task, averaged over 24 images from the Kodak dataset.}
\label{tab:kodak}
\scriptsize
\setlength{\tabcolsep}{1.5pt}
\begin{tabular*}{\linewidth}{@{\extracolsep{\fill}}lccccccccccccccc@{}}
\toprule
\multirow{2}{*}{Method} & \multicolumn{3}{c}{Time to PSNR $\downarrow$} & \multicolumn{3}{c}{Time to SSIM $\downarrow$} & \multicolumn{3}{c}{Time to LPIPS $\downarrow$}  & \multicolumn{3}{c}{500$^\text{th}$ Iteration}& \multicolumn{3}{c}{1000$^\text{th}$ Iteration}\\
\cmidrule(lr){2-4}\cmidrule(lr){5-7}\cmidrule(lr){8-10}\cmidrule(lr){11-13}\cmidrule(lr){14-16}
 & 25 & 30 & 35 & 0.7 & 0.8 & 0.9 & 0.3 & 0.2 & 0.1 & PSNR $\uparrow$ & SSIM $\uparrow$ & LPIPS $\downarrow$ & PSNR $\uparrow$ & SSIM $\uparrow$ & LPIPS $\downarrow$\\
\midrule
Full & 16.96 & 53.86 & 125.95 & 21.80 & 44.91 & 97.77 & 54.00 & 82.17 & 132.43 & 27.424 & 0.7316 & 0.4370 & 30.450 & 0.8249 & 0.2743 \\
\midrule
Uniform & 6.29 & 28.01 & 75.28 & 7.80 & 18.43 & 48.96 & 19.72 & 30.16 & 65.88 & 27.043 & 0.7201 & 0.4510 & 29.512 & 0.8131 & 0.3087 \\
EGRA & 8.78 & 35.73 & 97.43 & 12.18 & 22.55 & 60.58 & 30.41 & 46.88 & 87.65 & 27.050 & 0.7205 & 0.4502 & 29.540 & 0.8137 & 0.3073 \\
Soft & 9.66 & 33.52 & 85.57 & 14.49 & 27.25 & 69.53 & 36.99 & 53.80 & 88.29 & 27.852 & 0.7407 & 0.4504 & 31.120 & 0.8411 & 0.2716 \\
INT & 8.67 & 28.34 & 89.56 &  13.42 & 25.34 & 71.05 & 35.09 & 51.68 & 77.06 & 27.849 & 0.7393 & 0.4557 & 31.149 & 0.8428 & 0.2706 \\
EVOS & 8.86 & 26.03 & 75.45 &10.78 & 23.51 & 64.46 & 28.12 & 47.24 & 84.40 & 28.038 & 0.7458 & 0.4172 & 31.336 & 0.8494 & 0.2287 \\
E.S. & 6.78 & 20.65 & 63.36 & 7.61 & 19.71 & 46.16 & 20.19 & 30.19 & 62.72 & 27.899 & 0.7345 & 0.4270 & 31.596 & 0.8426 & 0.2336 \\
NINT & 6.28 & 19.89 & 61.55 & 7.09 & 16.40 & 52.43 & 17.10 & 26.27 & 56.48 & 28.073 & 0.7441 & 0.4211 & 31.374 & 0.8461 & 0.2360 \\
STaNS & \textbf{4.81} & \textbf{18.44} & \textbf{54.19} & \textbf{6.38} & \textbf{13.52} & \textbf{38.78} & \textbf{14.48} & \textbf{21.96} & \textbf{45.67}& \textbf{28.501} & \textbf{0.7580} & \textbf{0.3935} & \textbf{32.054} & \textbf{0.8544} & \textbf{0.2199} \\
\bottomrule
\end{tabular*}
\end{table*}

\begin{figure*}[!t]
\centering
\includegraphics[width=0.915\textwidth]{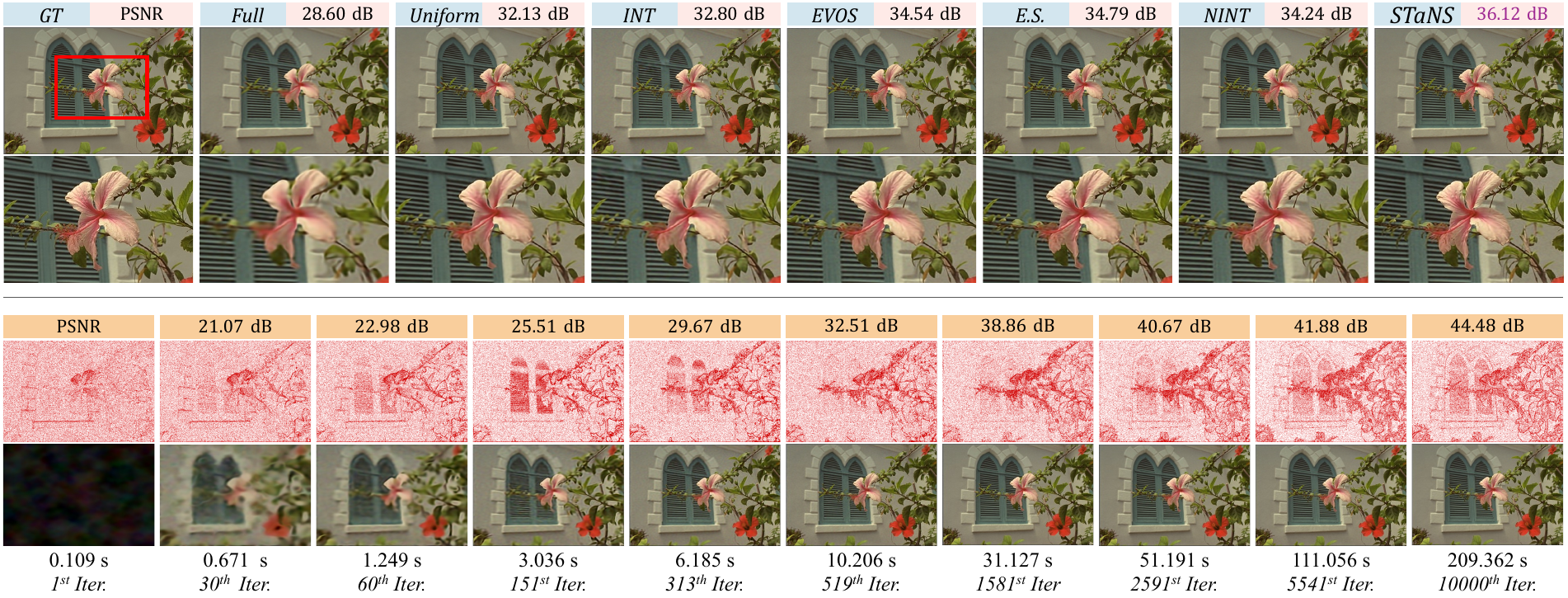}
\caption{Visual comparison and sampling evolution on \textit{kodim07} from the Kodak dataset.
\textbf{Upper half}: reconstruction comparison across methods after 20 seconds of training.
\textbf{Lower half}: STaNS sampled coordinates and reconstructed images across training.}
\label{fig:kodak}
\end{figure*}

\subsection{TaN Scoring and Probabilistic Sampling}\label{sec:scoring}

We now derive a stable coordinate-wise TaN score from the closed-form TaN sensitivity in Proposition~\ref{prop:closed-form-tan}.
Since the factor $p$ does not affect coordinate ranking, the TaN score is defined as
\begin{equation}\label{eq:score}
    s_i^t=(\|\mathbf{r}_i^t\|_2+\varepsilon)^{p-2}\left\|J_{f^\star}(\mathbf{x}_i)^\top \mathbf{r}_i^t\right\|_2,
\end{equation}
where $\varepsilon>0$ is a small stability constant and $p$ controls the sharpness of residual-magnitude modulation.
At iteration $t$, the scores $\{s_i^t\}_{i=1}^D$ are sanitized to finite nonnegative values, mean-normalized as $\{\bar{s}_i^t\}_{i=1}^D$, and smoothed using an exponential moving average (EMA) with factor $\beta\,\in\,[0,1)$:
\begin{equation}
    w_i^t
    =
    \beta w_i^{t-1}
    +
    (1-\beta)\bar{s}_i^t.
\end{equation}
The smoothed weights are then transformed into sampling probabilities:
\begin{equation}
    \pi_i^t
    =
    (1-\lambda)
    \frac{(w_i^t+\tau)^\alpha}
    {\sum_{j=1}^{D}(w_j^t+\tau)^\alpha}
    +
    \lambda\frac{1}{D},
\end{equation}
where $\alpha>0$ controls score concentration, $\tau>0$ is a small stability constant, and $\lambda\in[0,1)$ is the uniform exploration rate.
Together, $\boldsymbol{\pi}^t=(\pi_1^t,\ldots,\pi_D^t)$ defines the TaN sampling probabilities over all coordinate indices.
At iteration $t$, STaNS forms an index batch $\mathcal{B}_t\subseteq\{1,\ldots,D\}$ by weighted sampling without replacement using $\boldsymbol{\pi}^t$, and updates the INR by
\begin{equation}
\theta_{t+1}
=
\theta_t
-
\eta_t
\nabla_{\theta_t}
\frac{1}{|\mathcal{B}_t|}
\sum_{i\in\mathcal{B}_t}
\mathcal{L}\left(f_{\theta_t}(\mathbf{x}_i), \mathbf{y}_i\right).
\end{equation}

\section{Experiments}

\subsection{Implementation Details}

\paragraph{STaNS Settings.}
We set stability constants $\varepsilon\!=\!10^{-3}$ and $\tau\!=\!0.05$.
We use linear schedulers $\beta:0.7\rightarrow0.98$, $\alpha:1.0\rightarrow1.6$, $\lambda:0.15\rightarrow0.05$, and $\kappa_t:20\rightarrow5$ across training, where $\kappa_t$ denotes the refresh interval of TaN rescoring and coordinate resampling.
We set $p=4$.
For audio and images, $J_{f^\star}(\mathbf{x}_i)$ is estimated once at initialization using finite differences over neighboring temporal samples or pixels; for shapes represented as signed distance fields (SDFs), it is estimated as the mean unit normal of the $k=3$ nearest surface samples.
Additional estimation details are provided in Appendix~\ref{app:jac}.
Sensitivity studies on $\{\beta,\alpha,\lambda,\kappa_t,p\}$ are presented in Sec.~\ref{sec:sens}.

\paragraph{Baselines and Training Settings.}
We benchmark against leading INR sampling methods:
\textbf{(1)} Uniform Random Sampling (Uniform),
\textbf{(2)} EGRA~\citep{gai2023egra},
\textbf{(3)} Soft Mining~\citep{kheradmand2024accelerating},
\textbf{(4)} INT~\citep{zhang2024nonparametric},
\textbf{(5)} EVOS~\citep{zhang2025evos},
\textbf{(6)} E.S.~\citep{zhang2025expansive},
and \textbf{(7)} NINT~\citep{zhang2026ntk},
along with \textbf{(8)} full-coordinate training (Full).
All baselines follow their official settings, with reported times including initialization, scoring, sampling, and optimization costs.
All experiments are conducted on an NVIDIA RTX 4090 (24 GB) and averaged over three random seeds.
We employ a $6\!\times\!256$ SIREN MLP~\citep{sitzmann2020implicit} for audio and image data, and an $8\!\times\!512$ SIREN MLP for shape data, with a cosine learning-rate scheduler $\eta\!=\!10^{-4}\!\rightarrow\!10^{-5}$.
We set sampling ratio $|\mathcal{B}_t|/D\!=\!0.3$ for all samplers.
Evaluations on network sizes, sampling ratios, and INR backbones are provided in Appendix~\ref{app:size}, \ref{app:ratio}, and \ref{app:backbone}.

\subsection{Image Fitting Task}

We train an INR for 10,000 iterations per Kodak image~\citep{kodak} and evaluate reconstruction quality using PSNR, SSIM~\citep{wang2004image}, and LPIPS~\citep{zhang2018unreasonable}.
Table~\ref{tab:kodak} reports first-hit times at quality thresholds and reconstruction quality at the 500th and 1000th iterations.
STaNS consistently achieves the lowest first-hit times at all quality thresholds and the best iteration-budgeted quality, reducing time-to-quality by at least $23.41\%$ at PSNR $=25$~dB, $15.99\%$ at SSIM $=0.9$, and $19.14\%$ at LPIPS $=0.1$.
Compared with INT, a residual-only sampler that greedily selects the largest-residual coordinates, STaNS achieves markedly lower first-hit times, including a $34.93\%$ reduction at PSNR $=30$~dB, highlighting how TaN sensitivity gains informativeness by coupling the target-neighborhood structure with the evolving INR state.
Compared with full-coordinate training, it reduces first-hit time at LPIPS $=0.2$ from $82.17$~s to $21.96$~s, representing a $3.74\times$ speedup.
Fig.~\ref{fig:kodak} visualizes reconstruction quality and STaNS sampling dynamics on \textit{kodim07}.
In the upper half, STaNS achieves a leading PSNR of $36.12$~dB after 20 seconds and preserves sharper local structures than baselines, especially clearer petal details in the zoomed region.
The lower half further reveals the evolving nature of TaN sensitivity sampling.
\emph{STaNS first concentrates samples on the shutter before the 151st iteration, shifts toward petal regions around the 313th iteration after the shutter is well fitted, and later attends to window-frame blocks near the 5541st iteration.}
Together, these results show that TaN sensitivity combines target-neighborhood structure with evolving fitting errors to guide STaNS toward informative coordinates in underfitted regions, accelerating INR training.
Later-checkpoint results and additional visualizations are provided in Appendix~\ref{app:add}.

\begin{table*}[!t]
\centering
\caption{Quantitative results of SDF fitting task on the Stanford 3D Scanning Repository, reporting IoU and CHD at time and iteration (Iter.) checkpoints.
CHD values are reported in $10^{-3}$ units.}
\label{tab:sdf}
\renewcommand{\arraystretch}{0.88}
\scriptsize
\setlength{\tabcolsep}{1.5pt}
\begin{tabular*}{\linewidth}{@{\extracolsep{\fill}}llcccccccccccccccc@{}}
\toprule
\multirow{3}{*}{Method} & \multirow{3}{*}{Metric} & \multicolumn{4}{c}{\textit{Armadillo}} & \multicolumn{4}{c}{\textit{Lucy}} & \multicolumn{4}{c}{\textit{Happy Buddha}} & \multicolumn{4}{c}{\textit{Dragon}} \\
\cmidrule(lr){3-6}\cmidrule(lr){7-10}\cmidrule(lr){11-14}\cmidrule(lr){15-18}
 & & \multirow{2}{*}{5~s}  & \multirow{2}{*}{10~s} & \multirow{2}{*}{15~s} & 1000$^\text{th}$ &\multirow{2}{*}{5~s}  & \multirow{2}{*}{10~s} & \multirow{2}{*}{15~s} & 1000$^\text{th}$ & \multirow{2}{*}{5~s}  & \multirow{2}{*}{10~s} & \multirow{2}{*}{15~s} & 1000$^\text{th}$ & \multirow{2}{*}{5~s}  & \multirow{2}{*}{10~s} & \multirow{2}{*}{15~s} & 1000$^\text{th}$ \\
  & & & & & Iter. & & & & Iter. & & & & Iter. & & & & Iter. \\
\midrule
\multirow{2}{*}{Full} & IoU $\uparrow$ & 0.900 & 0.952 & 0.958 & 0.969 & 0.694 & 0.784 & 0.810 & 0.859 & 0.832 & 0.903 & 0.917 & 0.945 & 0.846 & 0.921 & 0.934 & 0.951 \\
 & CHD$\downarrow$& 7.819 & 6.333 & 6.194 & 6.083 & 22.764 & 18.710 & 17.808 & 13.616 & 9.199 & 7.326 & 7.036 & 6.168 & 8.822 & 6.867 & 6.693 & 6.260 \\
\midrule
\multirow{2}{*}{Uniform} & IoU $\uparrow$ & 0.931 & 0.953 & 0.962 & 0.966 & 0.793 & 0.817 & 0.841 & 0.836 & 0.901 & 0.915 & 0.920 & 0.934 & 0.920 & 0.935 & 0.940 & 0.961 \\
 & CHD$\downarrow$& 6.918 & 6.064 & 5.987 & 6.064 & 17.901 & 17.365 & 15.552 & 14.113 & 7.381 & 6.807 & 6.624 & 6.177 & 6.878 & 6.597 & 6.426 & 6.301 \\
\addlinespace[1pt]
\multirow{2}{*}{INT} & IoU $\uparrow$& 0.938 & 0.960 & 0.969 & 0.975 & 0.799 & 0.836 & 0.851 & 0.871 & 0.897 & 0.914 & 0.919 & 0.939 & 0.918 & 0.937 & 0.942 & 0.964 \\
 & CHD$\downarrow$& 6.687 & 6.045 & 6.013 & 5.941 & 16.405 & 14.371 & 14.212 & 12.168 & 7.426 & 6.737 & 6.603 & 6.236 & 6.880 & 6.622 & 6.410 & 6.206 \\
\addlinespace[1pt]
\multirow{2}{*}{EVOS} & IoU $\uparrow$ & 0.929 & 0.958 & 0.964 & 0.972 & 0.810 & 0.818 & 0.854 & 0.852 & 0.896 & 0.919 & 0.923 & 0.938 & 0.912 & 0.937 & 0.945 & 0.969 \\
 & CHD$\downarrow$& 6.842 & 6.095 & 6.046 & 5.979 & 15.409 & 14.754 & \textbf{13.598} & 12.990 & 7.332 & 6.640 & 6.532 & 6.014 & 7.071 & 6.578 & 6.420 & 6.241 \\
\addlinespace[1pt]
\multirow{2}{*}{NINT} & IoU $\uparrow$& 0.930 & 0.961 & 0.965 & 0.977 & 0.786 & 0.820 & 0.837 & 0.845 & 0.896 & 0.917 & 0.925 & 0.941 & 0.916 & 0.932 & 0.944 & 0.968 \\
 & CHD$\downarrow$& 6.786 & 6.086 & 5.949 & \textbf{5.888} & 16.190 & 15.448 & 15.099 & 13.877 & 7.445 & 6.623 & 6.613 & 5.953 & 6.923 & 6.633 & 6.415 & 6.198 \\
\addlinespace[1pt]
\multirow{2}{*}{STaNS} & IoU $\uparrow$& \textbf{0.959} & \textbf{0.970} & \textbf{0.973} & \textbf{0.991} & \textbf{0.810} & \textbf{0.850} & \textbf{0.860} & \textbf{0.879} & \textbf{0.919} & \textbf{0.932} & \textbf{0.941} & \textbf{0.948} & \textbf{0.942} & \textbf{0.956} & \textbf{0.961} & \textbf{0.973} \\
 & CHD$\downarrow$& \textbf{6.072} & \textbf{5.924} & \textbf{5.911} & 5.905 & \textbf{14.923} & \textbf{14.131} & 13.638 & \textbf{11.520} & \textbf{6.580} & \textbf{6.335} & \textbf{5.991} & \textbf{5.867} & \textbf{6.544} & \textbf{6.234} & \textbf{6.181} & \textbf{6.163} \\
\bottomrule
\end{tabular*}
\end{table*}

\begin{figure*}[!t]
\centering
\includegraphics[width=0.895\textwidth]{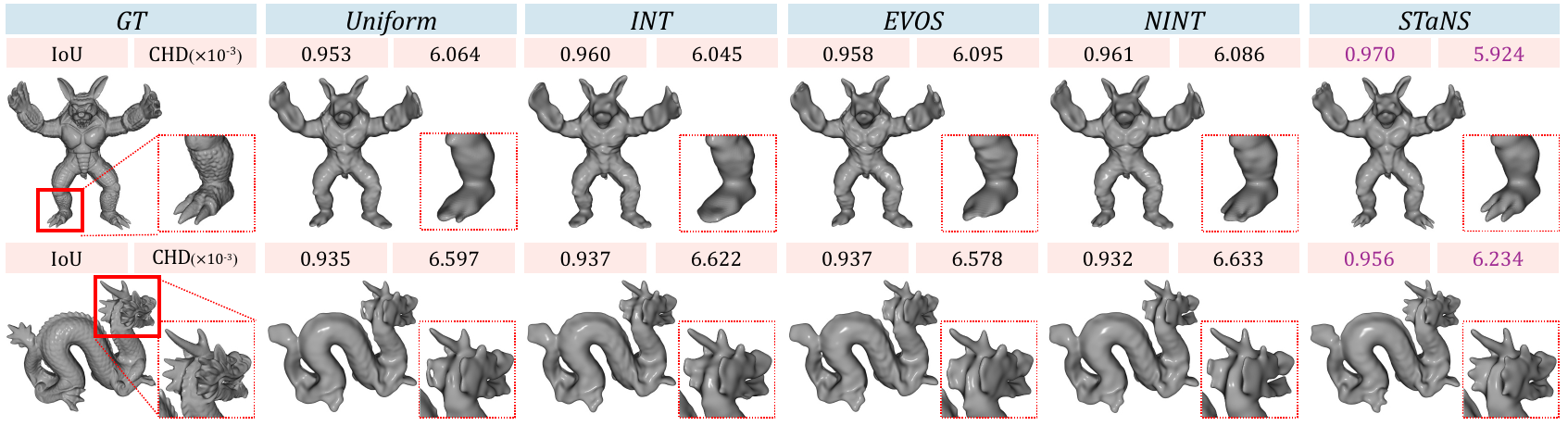}
\caption{Visual comparison of SDF reconstruction on \textit{Armadillo} and \textit{Dragon} from the Stanford 3D Scanning Repository after 10 seconds of training.
STaNS preserves finer geometric details, especially around the claw and horn regions.}
\label{fig:sdf}
\end{figure*}

\begin{table*}[!t]
\centering
\caption{Quantitative results of the audio fitting task on the LibriSpeech \textit{test-clean} split.}
\label{tab:audio}
\scriptsize
\setlength{\tabcolsep}{1.5pt}
\begin{tabular*}{\linewidth}{@{\extracolsep{\fill}}lcccccccccccccccccccc@{}}
\toprule
\multirow{3}{*}{Method} & \multicolumn{5}{c}{SI-SNR $\uparrow$} & \multicolumn{5}{c}{STOI $\uparrow$} & \multicolumn{5}{c}{PESQ $\uparrow$} & \multicolumn{5}{c}{PSNR $\uparrow$} \\
\cmidrule(lr){2-6}\cmidrule(lr){7-11}\cmidrule(lr){12-16}\cmidrule(lr){17-21}
 & \multirow{2}{*}{5~s} & \multirow{2}{*}{10~s} & \multirow{2}{*}{20~s} & 500$^\text{th}$ & 1000$^\text{th}$ & \multirow{2}{*}{5~s} & \multirow{2}{*}{10~s} & \multirow{2}{*}{20~s} & 500$^\text{th}$ & 1000$^\text{th}$ & \multirow{2}{*}{5~s} & \multirow{2}{*}{10~s} & \multirow{2}{*}{20~s} & 500$^\text{th}$ & 1000$^\text{th}$ & \multirow{2}{*}{5~s} & \multirow{2}{*}{10~s} & \multirow{2}{*}{20~s} & 500$^\text{th}$ & 1000$^\text{th}$  \\
 & & & & Iter. & Iter. & & & & Iter. & Iter. & & & & Iter. & Iter. & & & & Iter. & Iter. \\
\midrule
Full & 2.280 & 7.944 & 12.296 & 0.318 & 5.681 & 0.626 & 0.723 & 0.816 & 0.592 & 0.682 & 1.293 & 1.405 & 1.445 & 1.240 & 1.364 & 36.36 & 40.24 & 43.62 & 35.12 & 38.67 \\
\midrule
Uniform & 2.786 & 7.112 & 11.223 & -1.461 & 2.934 & 0.642 & 0.724 & 0.793 & 0.574 & 0.644 & 1.272 & 1.325 & 1.364 & 1.178 & 1.274 & 36.69 & 39.50 & 42.70 & 34.32 & 36.77\\
INT & 5.051 & 9.646 & 13.275 & 0.263 & 5.572 & 0.664 & 0.757 & 0.837 & 0.585 & 0.672 &  1.218 & 1.276 & 1.344 & 1.147 & 1.221 & 38.09 & 41.75 & 44.50 & 35.34 & 38.68\\
EVOS & 5.380 & 10.350 & 14.111 & -0.875 & 5.442 & 0.695 & 0.788 & 0.840 & 0.596 & 0.696 & 1.256 & 1.285 & 1.325 & 1.189 & 1.258 & 38.48 & 41.49 & 45.11 & 34.69 & 38.17\\
NINT & 5.959 & 10.890 & 13.970 & 1.403 & 6.457 & 0.676 & 0.775 & 0.851 & 0.604 & 0.688 & 1.305 & 1.405 & 1.471 & \textbf{1.211} & 1.318 & 38.85 & 42.48 & 45.10 & 35.99 & 39.31\\
STaNS & \textbf{7.927} & \textbf{11.885} & \textbf{14.118} & \textbf{2.811} & \textbf{8.114} & \textbf{0.717} & \textbf{0.806} & \textbf{0.856} & \textbf{0.630} & \textbf{0.721} & \textbf{1.310} & \textbf{1.411} & \textbf{1.486} & 1.200 & \textbf{1.324} & \textbf{40.13} & \textbf{43.19} & \textbf{45.23} & \textbf{36.81} & \textbf{40.30} \\
\bottomrule
\end{tabular*}
\end{table*}

\subsection{Signed Distance Field Fitting Task}

We conduct SDF fitting on \textit{Armadillo}, \textit{Lucy}, \textit{Happy Buddha}, and \textit{Dragon} from the Stanford 3D Scanning Repository~\citep{stanford3d}.
Each shape is represented by an SDF and trained for 3000 iterations, with $20{,}000$ training and $100{,}000$ evaluation points sampled around the surfaces.
Following EVOS~\citep{zhang2025evos}, we compare STaNS with Full, Uniform, INT, EVOS, and NINT, excluding methods incompatible with SDF reconstruction.
All methods sample points at two scales using Laplacian noise with variance $0.1$ for half the points and $0.001$ for the rest.
We refresh the training pool and reinitialize all samplers every 200 iterations, keeping the evaluation pool fixed.
Reported times exclude pool refreshes.
Table~\ref{tab:sdf} reports Intersection over Union (IoU) and Chamfer Distance (CHD) at time and iteration checkpoints.
Across four shapes, STaNS achieves the best IoU at all 16 checkpoints and the lowest CHD at 14 of 16, demonstrating consistent gains across both time and iteration budgets.
The gains are especially clear on \textit{Dragon} at 10 seconds, where STaNS improves IoU from $0.937$ to $0.956$ and reduces CHD from $6.578\times10^{-3}$ to $6.234\times10^{-3}$.
Fig.~\ref{fig:sdf} visually compares SDF reconstruction on \textit{Armadillo} and \textit{Dragon} after 10 seconds of training.
Compared with baselines, STaNS more clearly preserves thin geometric structures and high-curvature details, especially around the claws of \textit{Armadillo} and the horns of \textit{Dragon}.
These results suggest that STaNS uses TaN sensitivity to prioritize unresolved geometric details and accelerate implicit surface reconstruction.

\begin{table*}[!t]
\centering
\caption{Comparisons of sampling components, runtime overhead, and computational cost on image fitting task, averaged over 24 images from the Kodak dataset.}
\label{tab:timecost}
\scriptsize
\setlength{\tabcolsep}{1.5pt}
\begin{tabular*}{\linewidth}{@{\extracolsep{\fill}}lcccccccc@{}}
\toprule
\multirow{3}{*}{Method} & \multicolumn{3}{c}{Sampling Components}
& \multicolumn{3}{c}{Runtime Overhead (ms)} & \multicolumn{2}{c}{Computational Cost} \\
\cmidrule(lr){2-4}\cmidrule(lr){5-7}\cmidrule(lr){8-9}
&Static & Dynamic & Dynamic & Static & Dynamic& \multirow{2}{*}{Sampling} & Peak VRAM  & TFLOPs to \\
 & Target Structure & Fitting Residual  & INR Structure &Precompute &Update & & (GiB) $\downarrow$ & PSNR $\!=\!30$~dB $\downarrow$\\
\midrule
Uniform& -- & -- & -- & -- & -- & 1.69 & 1.610 & 271.62 \\
INT& -- & $\checkmark$ & -- & -- & 21.96 & 0.20 & 1.610 & 309.83 \\
EVOS & $\checkmark$ & $\checkmark$ & $\checkmark$ & 1.84 & 23.60 & 22.10 & 5.302 & 327.13\\
E.S. & $\checkmark$ & -- & -- & 0.87 & -- & 2.12 & 1.611 & 239.95 \\
NINT & -- & $\checkmark$ & $\checkmark$ & -- & 256.30 & 2.72 & 22.191 & 355.76\\
STaNS & $\checkmark$ & $\checkmark$ & -- & 1.46 & 22.11 & 9.57 & 1.621 & 210.82 \\
\bottomrule
\end{tabular*}
\end{table*}

\begin{table*}[!t]
\centering
\caption{Quantitative results of NeRF reconstruction on the NeRF Synthetic dataset, averaged across all eight scenes with 200 test views per scene.
P, S, and L denote PSNR, SSIM, and LPIPS.}
\label{tab:nerf}
\scriptsize
\setlength{\tabcolsep}{1.5pt}
\begin{tabular*}{\linewidth}{@{\extracolsep{\fill}}lrrrrrrrrrrrrrrr@{}}
\toprule
 \multirow{2}{*}{Method} & \multicolumn{3}{c}{10-second training} & \multicolumn{3}{c}{30-second training} & \multicolumn{3}{c}{5k$^\text{th}$ Iteration} & \multicolumn{3}{c}{15k$^\text{th}$ Iteration} & \multicolumn{3}{c}{30k$^\text{th}$ Iteration} \\
\cmidrule(lr){2-4}\cmidrule(lr){5-7}\cmidrule(lr){8-10}\cmidrule(lr){11-13}\cmidrule(lr){14-16}
 & P $\uparrow$ & S $\uparrow$ & L $\downarrow$ & P $\uparrow$ & S $\uparrow$ & L $\downarrow$ & P  $\uparrow$ & S $\uparrow$ & L $\downarrow$ & P $\uparrow$ & S $\uparrow$ & L $\downarrow$ & P  $\uparrow$ & S $\uparrow$ & L $\downarrow$ \\
\midrule
Uniform & 24.876 & 0.880 & 0.159 & 26.946 & 0.907 & 0.124 & 29.143 & 0.933 & 0.097 & 31.623 & 0.954 & 0.069 & 32.738 & 0.961 & 0.055 \\
Soft & 23.307 & 0.856 & 0.199 & 25.749 & 0.888 & 0.155 & 29.885 & 0.938 & 0.095 & 31.676 & 0.947 & 0.066 & 32.772 & 0.958 & 0.054 \\
EGRA & 23.983 & 0.868 & 0.176 & 25.947 & 0.894 & 0.140 & 29.225 & 0.933 & 0.096 & 31.578 & 0.953 & 0.065 & 32.648 & 0.960 & 0.052 \\
E.S. & 25.240 & 0.883 & 0.153 & 27.524 & 0.911 & 0.122 & 30.206 & 0.939 & 0.090 & 32.319 & 0.955 & 0.064 & 32.941 & 0.957 & 0.053 \\
STaNS & \textbf{25.832} & \textbf{0.893} & \textbf{0.140} & \textbf{27.897} & \textbf{0.919} & \textbf{0.105} & \textbf{30.546} & \textbf{0.945} & \textbf{0.076} & \textbf{32.632} & \textbf{0.959} & \textbf{0.055} & \textbf{33.257} & \textbf{0.963} & \textbf{0.046} \\
\bottomrule
\end{tabular*}
\end{table*}

\begin{figure*}[!t]
\centering
\includegraphics[width=0.7225\textwidth]{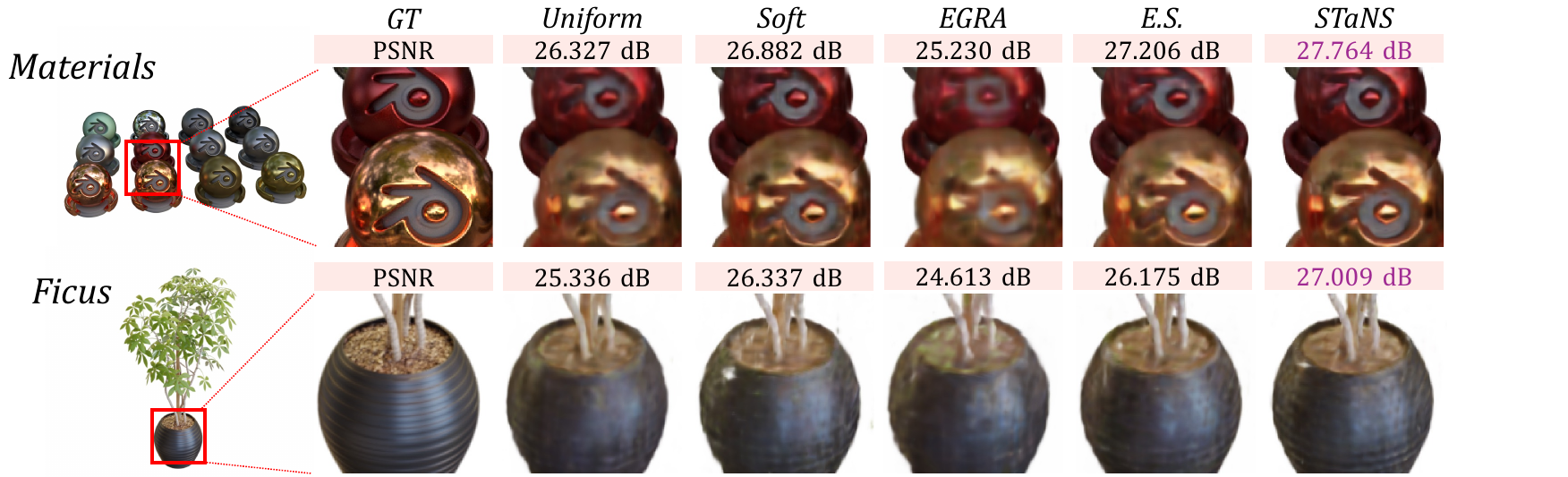}
\caption{Visual comparison of NeRF reconstruction on the Materials (\textit{test view 148}) and Ficus (\textit{test view 54}) scenes from the NeRF Synthetic dataset after 30 seconds of training.}
\label{fig:nerf}
\end{figure*}

\subsection{Audio Fitting Task}

We fit the first 2 seconds of each \textit{test-clean} clip from LibriSpeech~\citep{panayotov2015librispeech} for 5000 iterations and evaluate SI-SNR~\citep{le2019sdr}, STOI~\citep{taal2011algorithm}, PESQ~\citep{rix2001perceptual}, and PSNR.
Following EVOS~\citep{zhang2025evos}, we compare STaNS with Full, Uniform, INT, EVOS, and NINT, excluding baselines incompatible with audio.
Table~\ref{tab:audio} reports averages over 2,620 clips.
STaNS leads the sampling baselines in most comparisons, with gains of $1.968$~dB in SI-SNR and $1.28$~dB in PSNR at 5 seconds.
These results show that STaNS selects more informative temporal coordinates, enabling faster recovery of perceptually meaningful audio structure.
For per-clip waveform errors and mean RMSE over time, see Figs.~\ref{fig:audio_error} and~\ref{fig:audio_err_curve} in Appendix~\ref{app:add}.

\subsection{Sampling Overhead Evaluation}\label{sec:over}

Table~\ref{tab:timecost} compares sampling components, runtime overhead, and computational cost on Kodak image fitting with NVIDIA RTX 4090 (24 GB), averaged over 24 images ($768\times512$).
\textbf{Static Precompute} measures one-time target structure computation, while \textbf{Dynamic Update} and \textbf{Sampling} measure criterion refresh and fresh-subset generation on active sampling iterations.
Notably, STaNS incurs only $31.68$~ms per active event, $87.77\%$ lower than NINT and $30.68\%$ lower than EVOS. It nearly matches INT's dynamic update cost ($22.11$ vs.\ $21.96$~ms), while leveraging a $1.46$~ms precompute to couple target-neighborhood structure with the evolving INR state for informative INR sampling.
STaNS requires the fewest FLOPs to reach 30 dB PSNR (210.82 TFLOPs), $12.14\%$ fewer than the strongest competing baseline.
Peak VRAM usage is $1.621$ GiB, $92.70\%$ and $69.43\%$ lower than for NINT and EVOS, respectively.
Compared with INT ($1.610$ GiB), the additional GPU memory is $0.011$ GiB, consistent with the measured memory of the static signal-local Jacobian ($\sim\!8.8\times10^{-3}$ GiB) and the EMA scoring field ($\sim\!1.5\times10^{-3}$ GiB).

\begin{table*}[!t]
\centering
\caption{Hyperparameter sensitivity and component ablation studies on Kodak image fitting task.}
\label{tab:ablation}
\scriptsize
\setlength{\tabcolsep}{1.5pt}
\begin{tabular*}{\linewidth}{@{\extracolsep{\fill}}llccccccccccccccc@{}}
\toprule
\multirow{2}{*}{Group} & \multirow{2}{*}{Setting} & \multicolumn{3}{c}{Time to PSNR $\downarrow$} & \multicolumn{3}{c}{Time to SSIM $\downarrow$} & \multicolumn{3}{c}{Time to LPIPS $\downarrow$} & \multicolumn{3}{c}{500$^\text{th}$ Iteration} & \multicolumn{3}{c}{1000$^\text{th}$ Iteration} \\
\cmidrule(lr){3-5}\cmidrule(lr){6-8}\cmidrule(lr){9-11}\cmidrule(lr){12-14}\cmidrule(lr){15-17}
 & & 25 & 30 & 35 & 0.70 & 0.80 & 0.90 & 0.3 & 0.2 & 0.1 & PSNR $\uparrow$ & SSIM $\uparrow$ & LPIPS $\downarrow$ & PSNR $\uparrow$ & SSIM $\uparrow$ & LPIPS $\downarrow$ \\
\midrule
 & Default & 4.81 & 18.44 & \textbf{54.19} & 6.38 & 13.52 & \textbf{38.78} & 14.48 & 21.96 & 45.67 & 28.501 & 0.7580 & 0.3935 & \textbf{32.054} & \textbf{0.8544} & 0.2199 \\
\midrule
$J_{f^\star}$ & \textit{w/o Jac.} & 6.63 & 25.77 & 76.46 & 10.95 & 22.52 & 65.71 & 26.82 & 48.30 & 71.55 & 27.792 & 0.7490 & 0.4199 & 30.908 & 0.8469 & 0.2311 \\
$\mathbf{r_i^t}$ & \textit{w/o Res.} & 8.43 & 31.95 & 93.16 & 17.04 & 25.67 & 73.56 & 36.56 & 56.33 & 89.78 & 26.963 & 0.7206 & 0.4567 & 29.553 & 0.8097 & 0.2858 \\
$J_{f^\star}^\top \mathbf{r}_i^t$ & \textit{w/o Proj.} & 5.19 & 19.94 & 58.48 & 6.57 & 14.53 & 46.79 & 14.81 & 22.99 & 55.38 & 28.040 & 0.7449 & 0.4116 & 31.103 & 0.8343 & 0.2332  \\
\midrule
$p$ & 1$^\S$ & 5.79 & 22.70 & 63.15 & 7.47 & 16.42 & 55.55 & 17.36 & 27.66 & 62.38 & 27.827 & 0.7345 & 0.4322 & 30.757 & 0.8243 & 0.2666 \\
 & 2 & 5.00 & 19.66 & 61.32 & 6.64 & 14.35 & 50.54 & 15.18 & 23.55 & 51.82 & 28.410 & 0.7534 & 0.4039 & 31.554 & 0.8416 & 0.2283 \\
 & 3 & 4.81 & 18.56 & 55.26 & 6.38 & 13.62 & 44.23 & 14.60 & 22.31 & 48.21 & 28.550 & 0.7585 & 0.3941 & 31.714 & 0.8468 & 0.2186 \\
 & 6 & 4.99 & 19.00 & 55.23 & 6.65 & 14.21 & 40.70 & 15.33 & 23.14 & 45.66 & 28.239 & 0.7507 & 0.4024 & 31.236 & 0.8411 & 0.2344 \\
\midrule
$\beta$ & 0.0$^\dagger$ & 5.65 & 24.48 & 68.42 & 7.30 & 16.21 & 48.68 & 17.14 & 27.14 & 63.28 & 28.032 & 0.7423 & 0.4208 & 30.721 & 0.8278 & 0.2632 \\
 & 0.8 & 4.86 & \textbf{17.39} & 56.35 & 6.37 & 13.54 & 42.29 & \textbf{14.41} & \textbf{21.73} & \textbf{44.80} & 28.486 & 0.7574 & 0.3941 & 31.733 & 0.8483 & \textbf{0.2155} \\
  $\lambda$ & 0.0$^\ddagger$ & \textbf{4.78} & 17.43 & 56.35 & 6.37 & 13.69 & 45.95 & 14.63 & 23.05 & 49.85 & \textbf{28.561} & 0.7588 & 0.3962 & 31.714 & 0.8463 & 0.2227 \\
  & 0.2 & 4.81 & 18.32 & 54.49 & 6.43 & \textbf{13.49} & 41.81 & 14.59 & 22.01 & 44.87 & 28.469 & 0.7575 & 0.3928 & 31.558 & 0.8472 & 0.2203 \\
$\alpha$ & 0.5 & 4.99 & 19.30 & 56.32 & 6.47 & 13.67 & 39.83 & 14.68 & 22.77 & 46.03 & 28.395 & 0.7557 & 0.3962 & 31.496 & 0.8466 & 0.2242 \\
 & 1.0 & 4.84 & 18.13 & 55.03 & \textbf{6.36} & 13.50 & 41.99 & 14.56 & 22.22 & 46.42 & 28.512 & 0.7579 & 0.3936 & 31.598 & 0.8470 & 0.2212 \\
 & 2.0 & 5.32 & 20.67 & 60.54 & 7.08 & 15.35 & 43.34 & 16.64 & 25.65 & 49.78 & 27.897 & 0.7407 & 0.4168 & 30.678 & 0.8303 & 0.2549 \\
 $\kappa_t$& 5 & 5.88 & 21.59 & 70.76 & 7.95 & 16.48 & 48.51 & 18.60 & 27.96 & 58.65 & 28.433 & 0.7581 & 0.3950 & 31.668 & 0.8521 & 0.2224 \\
 & 10 & 5.11 & 18.87 & 60.32 & 6.89 & 14.46 & 43.94 & 16.12 & 24.22 & 50.72 & 28.558 & \textbf{0.7597} & \textbf{0.3917} & 31.767 & 0.8513 & 0.2196 \\
  & 20 & 4.83 & 18.45 & 61.17 & 6.44 & 13.56 & 43.70 & 14.69 & 22.44 & 48.53 & 28.518 & 0.7588 & 0.3921 & 31.687 & 0.8491 & 0.2167 \\
\bottomrule
\addlinespace[2pt]
\multicolumn{17}{l}{{$\dagger$ is the variant without EMA. $\ddagger$ is the variant without uniform exploration. $\S$ is the variant without residual-magnitude modulation.}}
\end{tabular*}
\end{table*}

\subsection{Neural Radiance Field Fitting Task}

We conduct NeRF fitting using the NeRF Synthetic dataset~\citep{mildenhall2021nerf}, comparing STaNS with Uniform, Soft, EGRA, and E.S.
Following E.S., we use TensoRF~\citep{chen2022tensorf} as the backbone and sample $|\mathcal{B}_t|=4096$ rays per iteration.
For STaNS, we use $p=2$, $\alpha=0.5$, and $\kappa_t=30$.
Table~\ref{tab:nerf} reports results at fixed time and iteration checkpoints.
STaNS consistently achieves the best performance across all metrics and checkpoints.
At 30 seconds and the 5,000th iteration, STaNS reduces LPIPS by $13.93\%$ and $15.56\%$ over the strongest competing method, while improving PSNR by $0.373$ dB and $0.340$ dB, respectively.
Fig.~\ref{fig:nerf} visually compares NeRF reconstruction on Materials and Ficus after 30 seconds of training. STaNS achieves the highest PSNR on both views ($27.764$ and $27.009$~dB), exceeding the best baseline by $0.558$ and $0.672$~dB, respectively. It preserves more reflective details on Materials and finer surface textures on the Ficus pot.
Together, these results show that STaNS selects informative rays to accelerate NeRF reconstruction and preserve fine scene details under a limited training budget.

\subsection{Sensitivity and Ablation Studies}\label{sec:sens}

We average sensitivity and ablation results over 24 Kodak images.
Table~\ref{tab:ablation} shows that the default performs best overall, while variants such as $\beta=0.8$ remain competitive, indicating robustness to hyperparameter choices and the value of each component.

\textbf{TaN Sensitivity Components and Coupling Forms.}
We construct three ablation variants: \textbf{(1)} \textit{w/o Jac.}, which removes the signal-local Jacobian term and uses \(s_i^t=(\|\mathbf r_i^t\|_2+\varepsilon)^{p-2}\|\mathbf r_i^t\|_2\);
\textbf{(2)} \textit{w/o Res.}, which removes residual dependence and uses \(s_i^t=\|J_{f^\star}(\mathbf x_i)^\top\|_2\);
\textbf{(3)} \textit{w/o Proj.}, which replaces the residual-Jacobian projection with the product of their norms and uses $s_i^t=(\|\mathbf r_i^t\|_2+\varepsilon)^{p-1}\|J_{f^\star}(\mathbf{x}_i)^\top\|_2$.
Removing either component consistently degrades metrics, with the time to PSNR $=35$~dB increasing from $54.19$ s to $76.46$ s and $93.16$ s, respectively.
Compared with \textit{w/o Proj.}, STaNS reduces the time to PSNR $=35$~dB and SSIM $=0.9$ by $7.34\%$ and $17.12\%$, and improves the 1000th-iteration PSNR by $0.951$ dB, demonstrating the benefit of accounting for directional alignment across output channels.
Both target-neighborhood structure and the evolving INR state inform sampling, and their directional coupling in TaN sensitivity further accelerates training.
We further analyze near-cancellation in the residual--Jacobian projection in Appendix~\ref{app:cancel}.

\noindent\textbf{TaN Mismatch Order.}
For $p\!=\!1$ and $\varepsilon\! \ll\! \|\mathbf r_i^t\|_2$, the score approximates $\|J_{f^\star}(\mathbf{x}_i)^\top\widehat{\mathbf r}_i^t\|_2$, largely removing residual magnitude effects and degrading performance.
Increasing $p$ strengthens this modulation, with $p=3$ yielding the highest 500-iteration PSNR and $p=4$ the best overall balance, while $p=6$ generally degrades performance.
This highlights the importance of balanced residual-magnitude modulation in TaN sensitivity for informative sampling.

\noindent\textbf{Sampling Hyperparameters.} The EMA factor $\beta$ and exploration rate $\lambda$ stabilize sampling, while concentration $\alpha$ and refresh interval $\kappa_t$ control adaptivity. $\beta=0.8$ performs competitively, whereas removing EMA ($\beta=0.0$) slows quality improvement. Likewise, $\lambda=0.0$ slightly improves early thresholds but degrades later performance, highlighting the benefit of exploration. Excessive concentration ($\alpha=2.0$) reduces diversity. Fixed refresh intervals can improve quality at a given iteration without reducing training time. For example, refreshing every 10 iterations yields the highest SSIM at iteration 500 ($0.7597$). Yet this setting takes $43.94$~s to reach SSIM $=0.9$, compared with $38.78$~s for the default schedule, which shortens the refresh interval from 20 to 5 iterations. Overall, the default schedules balance sampling diversity, rescoring overhead, and adaptation to the evolving INR state.

\section{Conclusion}

We introduce STaNS, a lightweight INR sampling strategy that views each observed coordinate as a target-neighborhood representative of the underlying continuous target function.
By defining TaN mismatch and TaN sensitivity, we derive a closed-form criterion that couples the target-neighborhood structure with the evolving INR state, yielding coordinate-wise TaN scores for probabilistic sampling of informative coordinate subsets for efficient INR training.
Across diverse tasks and metrics, STaNS reduces time-to-quality by up to $23.41\%$ over existing INR samplers and achieves up to a $3.74\times$ speedup over full-coordinate training, demonstrating that sampling by TaN sensitivity delivers state-of-the-art INR training acceleration.

\bibliographystyle{icml2027}
\bibliography{references}

\clearpage
\appendix
\onecolumn
\section{Appendix}

\subsection{Adaptability Across Network Sizes}
\label{app:size}

\begin{table}[!htbp]
\centering
\caption{Quantitative comparison across network sizes on image fitting task, reporting first-hit times (seconds) to reach quality thresholds and reconstruction quality at iteration checkpoints.
Results are averaged over 24 images from the Kodak dataset.}
\label{tab:size}
\scriptsize
\setlength{\tabcolsep}{1.5pt}
\begin{tabular*}{\linewidth}{@{\extracolsep{\fill}}llccccccccccccccc@{}}
\toprule
\multirow{2}{*}{Network} & \multirow{2}{*}{Method} & \multicolumn{3}{c}{Time to PSNR $\downarrow$} & \multicolumn{3}{c}{Time to SSIM $\downarrow$} & \multicolumn{3}{c}{Time to LPIPS $\downarrow$} & \multicolumn{3}{c}{500$^\text{th}$ Iteration} & \multicolumn{3}{c}{1000$^\text{th}$ Iteration} \\
\cmidrule(lr){3-5}\cmidrule(lr){6-8}\cmidrule(lr){9-11}\cmidrule(lr){12-14}\cmidrule(lr){15-17}
& & 24 & 26 & 28 & 0.6 & 0.7 & 0.8 & 0.5 & 0.4 & 0.3 & PSNR$\uparrow$ & SSIM$\uparrow$ & LPIPS$\downarrow$ & PSNR$\uparrow$ & SSIM$\uparrow$ & LPIPS$\downarrow$ \\
\midrule
6x256$^\ast$ & Uniform & 4.64 & 9.33 & 18.82 & 3.68 & 7.80 & 18.43 & 7.94 & 12.83 & 19.72 & 27.043 & 0.7201 & 0.4510 & 29.512 & 0.8131 & 0.3087 \\
 & INT & 7.18 & 12.68 & 19.87 & 6.78 & 13.42 & 25.34 & 12.30 & 19.06 & 35.09 & 27.849 & 0.7393 & 0.4557 & 31.149 & 0.8428 & 0.2706 \\
 & EVOS & 7.34 & 11.92 & 17.28 & 5.10 & 10.78 & 23.51 & 10.39 & 16.19 & 28.12 & 28.038 & 0.7458 & 0.4172 & 31.336 & 0.8494 & 0.2287 \\
 & E.S. & 4.37 & 7.38 & 11.99 & 3.81 & 7.61 & 19.71 & 7.62 & 12.54 & 20.19 & 27.899 & 0.7345 & 0.4270 & 31.596 & 0.8426 & 0.2336 \\
 & NINT & 4.60 & 7.19 & 12.11 & 3.75 & 7.09 & 16.40 & 7.05 & 11.96 & 17.10 & 28.073 & 0.7441 & 0.4211 & 31.374 & 0.8461 & 0.2360 \\
 & STaNS & \textbf{3.67} & \textbf{6.20} & \textbf{10.40} & \textbf{3.11} & \textbf{6.38} & \textbf{13.52} & \textbf{6.49} & \textbf{9.75} & \textbf{14.48} & \textbf{28.501} & \textbf{0.7580} & \textbf{0.3935} & \textbf{32.054} & \textbf{0.8544} & \textbf{0.2199} \\
\midrule
6x128 & Uniform & 3.69 & 6.35 & 10.09 & 2.63 & 5.98 & 14.96 & 6.11 & 9.97 & 17.36 & 25.714 & 0.6668 & 0.5514 & 27.503 & 0.7384 & 0.4313 \\
 & INT & 6.34 & 10.52 & 16.20 & 5.02 & 9.14 & 21.16 & 10.98 & 17.97 & 31.45 & 26.379 & 0.6828 & 0.5554 & 28.435 & 0.7588 & 0.4235 \\
 & EVOS & 6.31 & 9.49 & 15.53 & 4.36 & 8.99 & 20.85 & 8.77 & 15.54 & 26.60 & 26.309 & 0.6789 & 0.5446 & 28.551 & 0.7600 & 0.3964 \\
 & E.S. & 3.77 & 6.27 & 10.10 & 2.95 & 6.79 & 15.88 & 6.30 & 10.06 & 17.31 & 26.405 & 0.6776 & 0.5347 & 28.417 & 0.7485 & 0.4036 \\
 & NINT & 3.79 & 5.99 & 9.60 & 2.62 & 6.06 & 14.23 & 5.71 & 9.38 & 15.05 & 26.614 & 0.6879 & 0.5259 & 28.723 & 0.7625 & 0.3952 \\
 & STaNS & \textbf{2.80} & \textbf{4.62} & \textbf{8.36} & \textbf{2.20} & \textbf{5.37} & \textbf{13.08} & \textbf{4.93} & \textbf{7.95} & \textbf{13.78} & \textbf{26.833} & \textbf{0.6971} & \textbf{0.5069} & \textbf{28.933} & \textbf{0.7668} & \textbf{0.3727} \\
\midrule
4x256 & Uniform & 5.19 & 10.61 & 14.79 & 3.90 & 8.05 & 20.95 & 8.49 & 12.80 & 21.55 & 25.478 & 0.6602 & 0.5563 & 27.801 & 0.7598 & 0.3934 \\
 & INT & 7.24 & 13.08 & 17.31 & 7.34 & 13.80 & 26.91 & 11.80 & 17.77 & 34.30 & 26.216 & 0.6792 & 0.5620 & 29.078 & 0.7882 & 0.3680 \\
 & EVOS & 7.65 & 14.12 & 16.92 & 5.87 & 11.82 & 25.41 & 10.82 & 15.63 & 29.58 & 26.113 & 0.6723 & 0.5473 & 29.049 & 0.7851 & 0.3388 \\
 & E.S. & 4.57 & 8.94 & 11.67 & 3.80 & 7.53 & 19.62 & 7.51 & 10.71 & 17.11 & 26.514 & 0.6861 & 0.5132 & 29.325 & 0.7884 & 0.3258 \\
 & NINT & 4.59 & 8.71 & 11.32 & 3.51 & 7.33 & 17.70 & 6.79 & 9.84 & 16.35 & 26.602 & 0.6923 & 0.5119 & 29.310 & 0.7949 & 0.3227 \\
 & STaNS & \textbf{3.84} & \textbf{7.90} & \textbf{10.02} & \textbf{3.11} & \textbf{6.69} & \textbf{15.95} & \textbf{6.31} & \textbf{8.96} & \textbf{14.38} & \textbf{27.013} & \textbf{0.7083} & \textbf{0.4765} & \textbf{29.731} & \textbf{0.7986} & \textbf{0.2998} \\
\midrule
8x64 & Uniform & 3.45 & 4.58 & - & 2.77 & 4.02 & - & 7.50 & 11.89 & - & 24.393 & 0.6252 & 0.6302 & 25.978 & 0.6771 & 0.5355 \\
 & INT & 5.36 & 6.63 & - & 5.04 & 6.69 & - & 11.32 & 18.65 & - & 24.757 & 0.6267 & 0.6432 & 26.336 & 0.6776 & 0.5481 \\
 & EVOS & 5.74 & 6.34 & - & 4.81 & 6.34 & - & 9.41 & 16.67 & - & 24.785 & 0.6282 & 0.6200 & 26.523 & 0.6803 & 0.5230 \\
 & E.S. & 4.46 & 5.15 & - & 4.09 & 5.02 & - & 7.32 & 11.61 & - & 24.575 & 0.6223 & 0.6294 & 26.264 & 0.6700 & 0.5292 \\
 & NINT & 5.03 & 5.89 & - & 4.66 & 5.33 & - & 7.58 & 10.12 & - & 24.905 & 0.6306 & 0.6183 & 26.555 & 0.6806 & 0.5142 \\
 & STaNS & \textbf{2.94} & \textbf{3.45} & - & \textbf{2.75} & \textbf{3.70} & - & \textbf{6.52} & \textbf{9.73} & - & \textbf{25.072} & \textbf{0.6370} & \textbf{0.6019} & \textbf{26.687} & \textbf{0.6868} & \textbf{0.5033} \\
\bottomrule
\addlinespace[2pt]
\multicolumn{17}{l}{{$\ast$ indicates the default setting in Table~1.}}
\end{tabular*}
\end{table}

We further examine the adaptability of STaNS beyond the default $6{\times}256$ SIREN MLP size by fitting Kodak images for 5,000 iterations with three smaller architectures: $6\times128$, $4\times256$, and $8\times64$.

Table~\ref{tab:size} reports first-hit times at PSNR, SSIM, and LPIPS thresholds and reconstruction quality at the 500th and 1000th iterations, where a dash indicates that the corresponding threshold is not reached within the training budget.
Across the default and three reduced configurations, STaNS consistently achieves the lowest first-hit times at every reachable threshold and the best reconstruction quality at both iteration checkpoints.
On the $6{\times}128$ network, STaNS reduces first-hit times by up to $24.12\%$ and achieves the best 1000th-iteration quality with $28.933$~dB PSNR, $0.7668$ SSIM, and $0.3727$ LPIPS.
On the $4{\times}256$ network, it reduces first-hit times by up to $15.97\%$, while on the compact $8{\times}64$ network, the reduction
reaches $24.67\%$.
These consistent gains exhibit the adaptability of STaNS across network sizes, demonstrating its effectiveness for accelerating INR training under variations in network width and depth.

Notably, at the early PSNR $=24$~dB threshold, Uniform is faster than INT and EVOS on all three reduced networks, while also outperforming E.S. and NINT on the $6{\times}128$ and $8{\times}64$ networks.
This reveals a trade-off between sampling informativeness and early-stage computational cost, especially for smaller networks where optimization becomes inexpensive and sampling accounts for a larger fraction of the training time.
INT relies on residual-only greedy sampling, EVOS introduces additional Laplacian-aware evolutionary operations, NINT incurs costly NTK-weighted updates, and E.S. uses fixed Sobel-derived edge anchors without adapting to the evolving INR state.
In contrast, STaNS balances this trade-off via the lightweight yet informative TaN sensitivity.
Consequently, STaNS reaches PSNR $=24$~dB in $2.80$ s, $3.84$ s, and $2.94$ s on the $6{\times}128$, $4{\times}256$, and $8{\times}64$ networks, respectively, while remaining the strongest method at all reachable later thresholds and fixed-iteration checkpoints.
These results demonstrate that coupling the once-computed target-neighborhood structure with the evolving INR state enables TaN sensitivity to achieve both efficient and effective coordinate sampling for substantial INR training acceleration.

\clearpage

\subsection{Adaptability Across Sampling Ratios}
\label{app:ratio}

\begin{table}[!htbp]
\centering
\caption{Quantitative comparison across sampling ratios on image fitting task, reporting first-hit times (seconds) to reach quality thresholds and reconstruction quality at iteration checkpoints.
Results are averaged over 24 images from the Kodak dataset.}
\label{tab:sampling_ratio_ablation_time}
\scriptsize
\setlength{\tabcolsep}{1.5pt}
\begin{tabular*}{\linewidth}{@{\extracolsep{\fill}}llccccccccccccccc@{}}
\toprule
Ratio & Method & \multicolumn{3}{c}{Time to PSNR $\downarrow$} & \multicolumn{3}{c}{Time to SSIM $\downarrow$} & \multicolumn{3}{c}{Time to LPIPS $\downarrow$} & \multicolumn{3}{c}{500$^\text{th}$ Iteration} & \multicolumn{3}{c}{1000$^\text{th}$ Iteration} \\
\cmidrule(lr){3-5}\cmidrule(lr){6-8}\cmidrule(lr){9-11}\cmidrule(lr){12-14}\cmidrule(lr){15-17}
 & & 25 & 30 & 35 & 0.7 & 0.8 & 0.9 & 0.3 & 0.2 & 0.1 &  PSNR$\uparrow$ & SSIM$\uparrow$ & LPIPS$\downarrow$ & PSNR$\uparrow$ & SSIM$\uparrow$ & LPIPS$\downarrow$ \\
\midrule
0.2 & Uniform & 4.55 & 17.17 & \textbf{49.16} & 5.41 & 12.74 & 32.37 & 13.98 & 22.41 & 45.65 & 26.859 & 0.7146 & 0.4583 & 29.063 & 0.8011 & 0.3279 \\
 & INT & 7.50 & 20.94 & 69.47 & 8.97 & 17.20 & 48.11 & 23.97 & 37.92 & 62.58 & 27.738 & 0.7294 & 0.4777 & 30.949 & 0.8273 & 0.2959 \\
 & EVOS & 7.05 & 18.37 & 65.63 & 8.95 & 18.11 & 44.45 & 22.70 & 35.94 & 59.92 & 27.238 & 0.7209 & 0.4526 & 30.195 & 0.8216 & 0.2754 \\
 & E.S. & 4.21 & 16.05 & 56.12 & 5.54 & 12.90 & 34.92 & 12.55 & 20.21 & 48.04 & 27.736 & 0.7241 & 0.4412 & 30.480 & 0.8165 & 0.2749 \\
 & NINT & 3.91 & 16.87 & 54.32 & 5.56 & 12.60 & 32.45 & 11.27 & 19.74 & 44.52 & 27.964 & 0.7363 & 0.4345 & 31.128 & \textbf{0.8359} & 0.2627 \\
 & STaNS & \textbf{3.67} & \textbf{15.99} & 49.71 & \textbf{4.82} & \textbf{11.89} & \textbf{30.48} & \textbf{10.33} & \textbf{18.65} & \textbf{42.65} & \textbf{28.364} & \textbf{0.7489} & \textbf{0.4002} & \textbf{31.432} & 0.8319 & \textbf{0.2427} \\
\midrule
0.3$^\ast$ & Uniform & 6.29 & 28.01 & 75.28 & 7.80 & 18.43 & 48.96 & 19.72 & 30.16 & 65.88 & 27.043 & 0.7201 & 0.4510 & 29.512 & 0.8131 & 0.3087 \\
 & INT & 8.67 & 28.34 & 89.56 &  13.42 & 25.34 & 71.05 & 35.09 & 51.68 & 77.06 & 27.849 & 0.7393 & 0.4557 & 31.149 & 0.8428 & 0.2706 \\
 & EVOS & 8.86 & 26.03 & 75.45 &10.78 & 23.51 & 64.46 & 28.12 & 47.24 & 84.40 & 28.038 & 0.7458 & 0.4172 & 31.336 & 0.8494 & 0.2287 \\
 & E.S. & 6.78 & 20.65 & 63.36 & 7.61 & 19.71 & 46.16 & 20.19 & 30.19 & 62.72 & 27.899 & 0.7345 & 0.4270 & 31.596 & 0.8426 & 0.2336 \\
 & NINT & 6.28 & 19.89 & 61.55 & 7.09 & 16.40 & 52.43 & 17.10 & 26.267 & 56.48 & 28.073 & 0.7441 & 0.4211 & 31.374 & 0.8461 & 0.2360 \\
 & STaNS & \textbf{4.81} & \textbf{18.44} & \textbf{54.19} & \textbf{6.38} & \textbf{13.52} & \textbf{38.78} & \textbf{14.48} & \textbf{21.96} & \textbf{45.67}& \textbf{28.501} & \textbf{0.7580} & \textbf{0.3935} & \textbf{32.054} & \textbf{0.8544} & \textbf{0.2199} \\
\midrule
0.5 & Uniform & 9.22 & 30.29 & 78.76 & 11.81 & 24.49 & 53.48 & 29.50 & 44.36 & 80.70 & 27.247 & 0.7265 & 0.4424 & 30.031 & 0.8252 & 0.2893 \\
 & INT & 11.74 & 36.69 & 95.01 & 16.00 & 33.93 & 77.42 & 42.85 & 65.06 & 104.62 & 27.733 & 0.7406 & 0.4358 & 30.873 & 0.8443 & 0.2604 \\
 & EVOS & 11.66 & 34.67 & 89.16 & 15.45 & 31.61 & 71.78 & 38.80 & 58.48 & 100.50 & 28.071 & 0.7426 & 0.4284 & 31.094 & 0.8537 & 0.2595 \\
 & E.S. & 8.37 & 26.26 & 74.59 & 10.97 & 22.37 & 52.46 & 25.74 & 38.41 & 69.61 & 27.949 & 0.7424 & 0.4182 & 31.147 & 0.8431 & 0.2502 \\
 & NINT & 8.31 & 27.32 & 72.26 & 11.05 & 23.76 & 51.22 & 24.84 & 38.24 & 70.64 & 27.972 & 0.7454 & 0.4188 & 31.184 & 0.8458 & 0.2489 \\
 & STaNS & \textbf{7.61} & \textbf{24.49} & \textbf{66.85} & \textbf{10.11} & \textbf{20.66} & \textbf{47.51} & \textbf{24.06} & \textbf{35.80} & \textbf{64.58} & \textbf{28.203} & \textbf{0.7542} & \textbf{0.4024} & \textbf{31.546} & \textbf{0.8559} & \textbf{0.2275} \\
\midrule
0.7 & Uniform & 12.38 & 39.44 & 98.97 & 15.90 & 32.78 & 70.70 & 39.34 & 58.74 & 100.83 & 27.334 & 0.7294 & 0.4391 & 30.286 & 0.8316 & 0.2787 \\
 & INT & 14.74 & 50.91 & 123.77 & 20.96 & 41.59 & 90.87 & 52.44 & 74.55 & 133.15 & 27.529 & 0.7353 & 0.4349 & 30.455 & 0.8336 & 0.2717 \\
 & EVOS & 14.28 & 48.51 & 117.68 & 19.84 & 39.16 & 86.33 & 49.19 & 68.22 & 124.90 & 27.814 & 0.7357 & \textbf{0.4178} & 30.717 & 0.8394 & 0.2657 \\
 & E.S. & 11.72 & 36.20 & 94.70 & 15.19 & 30.79 & 67.81 & 36.13 & 54.17 & 93.41 & 27.756 & 0.7398 & 0.4241 & 31.019 & 0.8432 & 0.2529 \\
 & NINT & 12.11 & 35.99 & 94.44 & 15.36 & 31.20 & 67.18 & 36.34 & 54.00 & 92.56 & 27.788 & 0.7409 & 0.4244 & 31.148 & 0.8465 & 0.2521 \\
 & STaNS & \textbf{11.38} & \textbf{35.59} & \textbf{91.12} & \textbf{14.67} & \textbf{30.10} & \textbf{65.83} & \textbf{35.52} & \textbf{52.86} & \textbf{90.85} & \textbf{27.837} & \textbf{0.7440} & 0.4194 & \textbf{31.272} & \textbf{0.8582} & \textbf{0.2453} \\
\bottomrule
\addlinespace[2pt]
\multicolumn{17}{l}{{$\ast$ indicates the default setting in Table~1.}}
\end{tabular*}
\end{table}

We further examine the adaptability of STaNS beyond the default sampling ratio $|\mathcal{B}_t|/D=0.3$ by fitting Kodak images for 10,000 iterations with smaller and larger ratios $|\mathcal{B}_t|/D\in\{0.2,0.5,0.7\}$.

Table~\ref{tab:sampling_ratio_ablation_time} reports first-hit times at PSNR, SSIM, and LPIPS thresholds and quality at the 500th and 1000th iterations.
Across sampling ratios, STaNS achieves the lowest first-hit times at 35 of 36 thresholds and the best quality in 22 of 24 fixed-iteration metrics.
Its maximum first-hit reductions over the strongest competing baseline reach $10.91\%$, $23.41\%$, $8.42\%$, and $3.52\%$ at ratios $0.2$, $0.3$, $0.5$, and $0.7$, respectively.
At the 1000th iteration, STaNS achieves the best PSNR and LPIPS at every ratio; at $0.5$ and $0.7$, it improves PSNR by $0.362$~dB and $0.124$~dB while reducing LPIPS by $8.60\%$ and $2.70\%$.
These results demonstrate consistent effectiveness across coordinate budgets.

Notably, at the small sampling ratio $|\mathcal{B}_t|/D=0.2$, Uniform remains competitive at late-stage thresholds because lower optimization cost makes sampling overhead more influential, reaching PSNR $=35$~dB slightly faster than STaNS ($49.16$~s vs.\ $49.71$~s).
Under this constrained budget, most sampling baselines fail to consistently translate fixed-iteration gains into faster threshold attainment: NINT outperforms Uniform at LPIPS $=0.1$ but is slightly slower at SSIM $=0.9$, while INT, EVOS, and E.S. are slower at both.
In contrast, STaNS surpasses Uniform at most late-stage thresholds, reaching SSIM $=0.9$ in $30.48$~s vs.\ $32.37$~s and LPIPS $=0.1$ in $42.65$~s vs.\ $45.65$~s, reductions of $5.84\%$ and $6.57\%$, respectively.
Together with its higher fixed-iteration quality, these results show that TaN sensitivity remains sufficiently informative to offset overhead even under tight coordinate budgets by coupling target-neighborhood structure with the evolving INR state.

\clearpage

\subsection{Additional Implementation Details}

\subsubsection{Estimation of Signal-Local Jacobian}
\label{app:jac}

For an audio signal, let $f^\star(\mathbf{x}_t):\mathbb{R}\rightarrow\mathbb{R}$ denote the target value at temporal sample $t$.
At an interior sample, we estimate its signal-local Jacobian using a centered finite difference:
\begin{equation}
\widehat{J_{f^\star}}
=\frac{f^\star(\mathbf{x}_{t+1})-f^\star(\mathbf{x}_{t-1})}{2}
\in\mathbb{R}^{1\times1}.
\label{eq:audio-finite-difference}
\end{equation}
We use a forward difference at the first sample and a backward difference at the last sample.
These differences are computed in sample-index units.

For an RGB image, let $f^\star_{i,j}:\mathbb{R}^{2}\rightarrow\mathbb{R}^3$ denote the
target value at pixel $(i,j)$.  At an interior pixel, we estimate
its signal-local Jacobian using centered finite differences:
\begin{equation}
\widehat{J_{f^\star}}
=\left[\frac{f^\star_{i,j+1}-f^\star_{i,j-1}}{2},
\frac{f^\star_{i+1,j}-f^\star_{i-1,j}}{2}\right]
\in\mathbb{R}^{3\times2}.
\label{eq:image-finite-difference}
\end{equation}
At image boundaries, we use the one-sided difference.
These differences are computed in pixel-index units.

For a shape represented by an SDF, i.e., $f^\star:\mathbb{R}^{3}\rightarrow\mathbb{R}$, surface points and normals are obtained from the oriented point cloud or PLY mesh data used to construct the SDF training set, and we estimate
its signal-local Jacobian by averaging the unit normals of the $k=3$
surface samples nearest to $\mathbf{x}_i$:
\begin{equation}
\widehat{J_{f^\star}}
=\left(\frac{1}{k}\sum_{m=1}^{k}\mathbf{n}_{q_m}\right)^{\top}
\in\mathbb{R}^{1\times3},
\label{eq:sdf-jacobian}
\end{equation}
where $\mathbf{n}_{q_m}$ is the unit normal of the $m$-th neighbor.

For NeRF fitting, each training camera ray $\mathbf{r}_{v,i,j}$ is associated
with the ground-truth RGB target $f^\star_{v,i,j}\in\mathbb{R}^{3}$ at pixel
$(i,j)$ of training view $v$.  We estimate its signal-local Jacobian from
neighboring target RGB pixels in the same view:
\begin{equation}
\widehat{J_{f^\star}}(\mathbf{r}_{v,i,j})
=\left[
\frac{f^\star_{v,i,j+1}-f^\star_{v,i,j-1}}{2},
\frac{f^\star_{v,i+1,j}-f^\star_{v,i-1,j}}{2}
\right]
\in\mathbb{R}^{3\times2}.
\label{eq:nerf-finite-difference}
\end{equation}
At image boundaries, we use the corresponding one-sided difference.
Thus, the Jacobian measures local variation of the target radiance signal
over image-plane coordinates around the ray.

The centered differences in Eqs.~\ref{eq:audio-finite-difference}, \ref{eq:image-finite-difference}, and \ref{eq:nerf-finite-difference} approximate the Jacobian in Eq.~\ref{eq:spectral_jacobian}.
Along each axis, they weight a Fourier mode of angular frequency $\Omega \in [-\pi, \pi]$ (radians per sample) by $\mathrm{i}\sin\Omega$ instead of the ideal $\mathrm{i}\Omega$.
The frequency weighting in Eq.~\ref{eq:spectral_jacobian} thus holds at low and mid frequencies, while content near the Nyquist limit $|\Omega| = \pi$ is attenuated.

\subsubsection{Mean-Normalization of TaN Scores}
Before applying EMA smoothing, we mean-normalize each TaN score as
\begin{equation}
\bar{s}_i^t
=\frac{s_i^t}{\max\!\left(\frac{1}{D}\sum_{j=1}^{D}s_j^t,
\epsilon_{\mathrm n}\right)},
\label{eq:score-mean-normalization}
\end{equation}
where $\epsilon_{\mathrm n}=10^{-12}$ prevents division by zero.

\clearpage

\subsection{Additional Results}\label{app:add}

\begin{table}[!htbp]
\centering
\caption{Extended iteration-conditioned results of image fitting task, reporting reconstruction quality at iteration checkpoints.
Results are averaged over 24 images from the Kodak dataset.}
\label{tab:paper_iteration_checkpoints}
\scriptsize
\setlength{\tabcolsep}{1.5pt}
\begin{tabular*}{\linewidth}{@{\extracolsep{\fill}}lccccccccccccccc@{}}
\toprule
Method & \multicolumn{3}{c}{500$^\text{th}$ Iteration} & \multicolumn{3}{c}{1000$^\text{th}$ Iteration} & \multicolumn{3}{c}{3000$^\text{th}$ Iteration} & \multicolumn{3}{c}{5000$^\text{th}$ Iteration} & \multicolumn{3}{c}{10000$^\text{th}$ Iteration} \\
\cmidrule(lr){2-4}\cmidrule(lr){5-7}\cmidrule(lr){8-10}\cmidrule(lr){11-13}\cmidrule(lr){14-16}
 & PSNR$\uparrow$ & SSIM$\uparrow$ & LPIPS$\downarrow$ & PSNR$\uparrow$ & SSIM$\uparrow$ & LPIPS$\downarrow$ & PSNR$\uparrow$ & SSIM$\uparrow$ & LPIPS$\downarrow$ & PSNR$\uparrow$ & SSIM$\uparrow$ & LPIPS$\downarrow$ & PSNR$\uparrow$ & SSIM$\uparrow$ & LPIPS$\downarrow$ \\
\midrule
Full & 27.424 & 0.7316 & 0.4370 & 30.450 & 0.8249 & 0.2743 & 36.353 & 0.9369 & 0.0777 & 38.663 & 0.9604 & 0.0354 & 42.568 & 0.9789 & 0.0111 \\
\midrule
Uniform & 27.043 & 0.7201 & 0.4510 & 29.512 & 0.8131 & 0.3087 & 34.559 & 0.9137 & 0.1095 & 36.697 & 0.9450 & 0.0695 & 41.184 & 0.9702 & 0.0268 \\
EGRA & 27.050 & 0.7205 & 0.4502 & 29.540 & 0.8137 & 0.3073 & 34.661 & 0.9115 & 0.1075 & 36.185 & 0.9378 & 0.0610 & 41.119 & 0.9699 & 0.0260 \\
Soft & 27.852 & 0.7407 & 0.4504 & 31.120 & 0.8411 & 0.2716 & 35.078 & 0.9126 & 0.0915 & 38.009 & 0.9460 & 0.0570 & 41.622 & 0.9705 & 0.0249 \\
INT & 27.849 & 0.7393 & 0.4557 & 31.149 & 0.8428 & 0.2706 & 35.272 & 0.9254 & 0.0942 & 38.104 & 0.9442 & 0.0491 & 41.590 & 0.9703 & 0.0253 \\
EVOS & 28.038 & 0.7458 & 0.4172 & 31.336 & 0.8494 & 0.2287 & 35.361 & 0.9275 & 0.0908 & 38.055 & 0.9428 & 0.0489 & 41.150 & 0.9711 & 0.0268 \\
E.S. & 27.899 & 0.7345 & 0.4270 & 31.596 & 0.8426 & 0.2336 & 35.480 & 0.9237 & 0.0927 & 37.082 & 0.9399 & 0.0683 & 40.197 & 0.9648 & 0.0347 \\
NINT & 28.073 & 0.7441 & 0.4211 & 31.374 & 0.8461 & 0.2360 & 35.660 & 0.9235 & \textbf{0.0867} & 38.102 & 0.9467 & 0.0493 & 41.662 & 0.9710 & 0.0256 \\
STaNS & \textbf{28.501} & \textbf{0.7580} & \textbf{0.3935} & \textbf{32.054} & \textbf{0.8544} & \textbf{0.2199} & \textbf{35.791} & \textbf{0.9295} & 0.0879 & \textbf{38.215} & \textbf{0.9563} & \textbf{0.0473} & \textbf{42.043} & \textbf{0.9717} & \textbf{0.0237} \\
\bottomrule
\end{tabular*}
\end{table}

Table~\ref{tab:paper_iteration_checkpoints} extends the iteration-conditioned comparison in Table~\ref{tab:kodak} to later training stages.
Among sampling methods, STaNS achieves the best PSNR and SSIM at all five checkpoints and the lowest LPIPS at four of them.
Although E.S. performs strongly at early checkpoints, its Sobel-derived edge anchors do not condition sampling on the evolving INR state, causing its performance to degrade noticeably at later stages and reach only $40.197$~dB PSNR at the 10,000th iteration.
In contrast, STaNS reaches $42.043$~dB PSNR, $0.9717$ SSIM, and $0.0237$ LPIPS, improving over the strongest sampling baseline by $0.381$~dB in PSNR and reducing LPIPS by $4.82\%$.
These results demonstrate that dynamically coupling target-neighborhood structure with the evolving reconstruction state allows STaNS to maintain its advantage throughout long-horizon training.

\begin{figure}[!htbp]
\centering
\includegraphics[width=\textwidth]{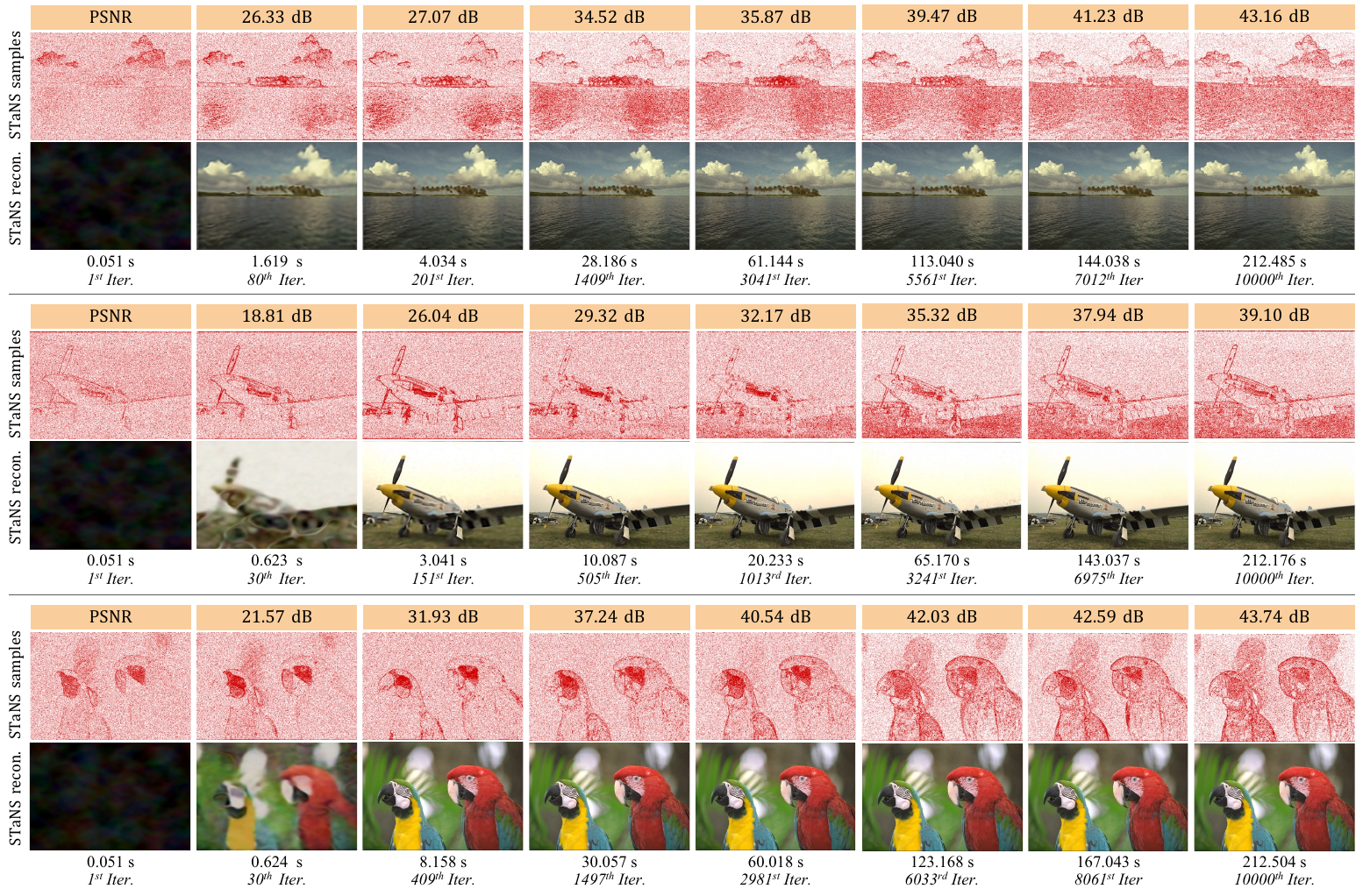}
\caption{Visualizations of STaNS sampling and reconstruction evolution on \textit{kodim16}, \textit{kodim20}, and \textit{kodim23}, shown from top to bottom.
For each image, the upper and lower rows show sampled coordinates highlighted in red and the corresponding reconstructions, illustrating how TaN sensitivity progressively redirects sampling toward unresolved target structures.}
\label{fig:more_tint}
\end{figure}

Fig.~\ref{fig:more_tint} visualizes STaNS sampling dynamics on \textit{kodim16}, \textit{kodim20}, and \textit{kodim23} from Kodak dataset.
On \textit{kodim16}, STaNS first concentrates on cloud boundaries and the tree-lined island before the 201st iteration, shifts toward the textured water surface around the 1409th iteration once the dominant skyline is well reconstructed, and later refines cloud contours and water ripples near the 5561st iteration.
On \textit{kodim20}, sampling initially traces the wing boundaries, engine cowling, and propeller outlines before the 151st iteration, then expands toward the flaps, landing gear, and grassland textures around the 1013th iteration, while continuing to attend to fuselage markings throughout training.
On \textit{kodim23}, STaNS first emphasizes the parrots' heads and beaks before the 409th iteration, follows their feather contours around the 1497th iteration, and later focuses on fine plumage and background foliage from the 6033rd iteration onward.
Eventually, the reconstructions on three images progressively improve to $43.16$, $39.10$, and $43.74$~dB PSNR at the 10,000-th iteration.
These transitions further show how TaN sensitivity dynamically redirects selection toward unresolved target structures as training progresses, enabling informative sampling for accelerated INR training.

\begin{figure}[!htbp]
\centering
\includegraphics[width=0.53\textwidth]{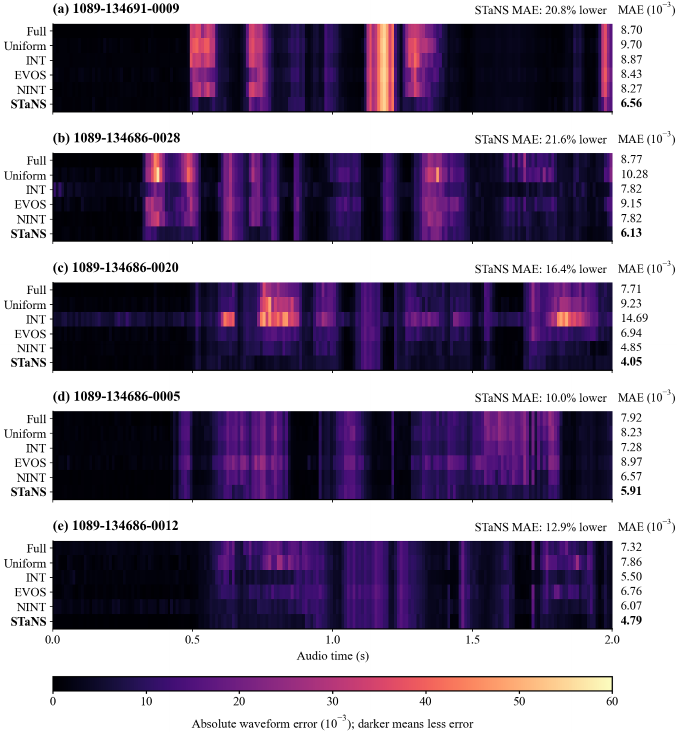}
\caption{Visual comparison of absolute waveform reconstruction errors on five LibriSpeech \textit{test-clean} clips after 10 seconds of training. Full-waveform MAE values are reported in $10^{-3}$ units.}
\label{fig:audio_error}
\end{figure}

\begin{figure}[!htbp]
\centering
\includegraphics[width=0.4\textwidth]{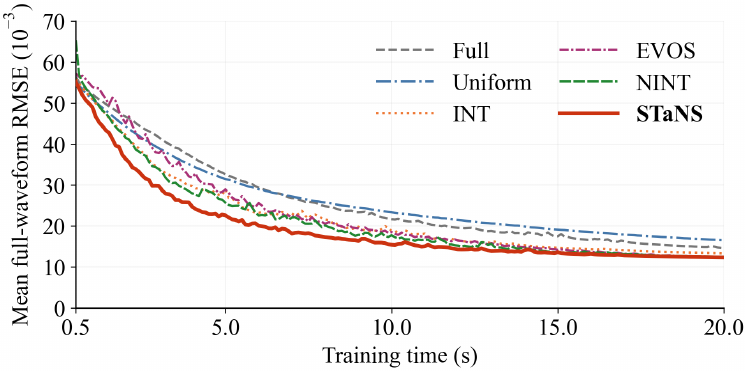}
\caption{Mean full-waveform RMSE ($\times 10^{-3}$) versus training time, averaged over 2,620 clips from LibriSpeech \textit{test-clean} split.}
\label{fig:audio_err_curve}
\end{figure}

Fig.~\ref{fig:audio_error} compares absolute waveform reconstruction errors on five LibriSpeech \textit{test-clean} clips after 10 seconds of training.
STaNS achieves the lowest full-waveform MAE across all five clips, reducing errors by up to $21.6\%$ over the strongest competing baseline for each clip.
Fig.~\ref{fig:audio_err_curve} shows the mean full-waveform RMSE across all 2,620 clips throughout training.
STaNS achieves the lowest RMSE at 5, 10, and 20 seconds, with reductions of $12.03\%$, $13.03\%$, and $0.50\%$ over the strongest competing baseline, respectively.
These results further demonstrate the effectiveness of STaNS in reducing waveform reconstruction errors under limited training budgets.

\clearpage

\subsection{Adaptability Across INR Backbones}
\label{app:backbone}

\begin{table}[!htbp]
\centering
\caption{Quantitative comparison across INR backbones on image fitting task, reporting first-hit times (seconds) to reach quality thresholds and reconstruction quality at iteration checkpoints.
Results are averaged over 24 images from the Kodak dataset.
A dash indicates that the corresponding threshold is not reached within the training budget.}
\label{tab:inr_backbone}
\scriptsize
\setlength{\tabcolsep}{1.5pt}
\begin{tabular*}{\linewidth}{@{\extracolsep{\fill}}llccccccccccccccc@{}}
\toprule
Net & Method & \multicolumn{3}{c}{Time to PSNR $\downarrow$} & \multicolumn{3}{c}{Time to SSIM $\downarrow$} & \multicolumn{3}{c}{Time to LPIPS $\downarrow$} & \multicolumn{3}{c}{500$^\text{th}$ Iteration} & \multicolumn{3}{c}{1000$^\text{th}$ Iteration} \\
\cmidrule(lr){3-5}\cmidrule(lr){6-8}\cmidrule(lr){9-11}\cmidrule(lr){12-14}\cmidrule(lr){15-17}
 & & 25 & 30 & 35 & 0.7 & 0.8 & 0.9 & 0.3 & 0.2 & 0.1 & PSNR$\uparrow$ & SSIM$\uparrow$ & LPIPS$\downarrow$ & PSNR$\uparrow$ & SSIM$\uparrow$ & LPIPS$\downarrow$ \\
\midrule
SIREN$^\ast$ & Uniform & 6.29 & 28.01 & 75.28 & 7.80 & 18.43 & 48.96 & 19.72 & 30.16 & 65.88 & 27.043 & 0.7201 & 0.4510 & 29.512 & 0.8131 & 0.3087 \\
&INT & 8.67 & 28.34 & 89.56 &  13.42 & 25.34 & 71.05 & 35.09 & 51.68 & 77.06 & 27.849 & 0.7393 & 0.4557 & 31.149 & 0.8428 & 0.2706 \\
&EVOS & 8.86 & 26.03 & 75.45 &10.78 & 23.51 & 64.46 & 28.12 & 47.24 & 84.40 & 28.038 & 0.7458 & 0.4172 & 31.336 & 0.8494 & 0.2287 \\
&E.S. & 6.78 & 20.65 & 63.36 & 7.61 & 19.71 & 46.16 & 20.19 & 30.19 & 62.72 & 27.899 & 0.7345 & 0.4270 & 31.596 & 0.8426 & 0.2336 \\
&NINT & 6.28 & 19.89 & 61.55 & 7.09 & 16.40 & 52.43 & 17.10 & 26.27 & 56.48 & 28.073 & 0.7441 & 0.4211 & 31.374 & 0.8461 & 0.2360 \\
&STaNS & \textbf{4.81} & \textbf{18.44} & \textbf{54.19} & \textbf{6.38} & \textbf{13.52} & \textbf{38.78} & \textbf{14.48} & \textbf{21.96} & \textbf{45.67}& \textbf{28.501} & \textbf{0.7580} & \textbf{0.3935} & \textbf{32.054} & \textbf{0.8544} & \textbf{0.2199} \\
\midrule
PE-MLP & Uniform & 28.40 & 63.30 & -- & 29.13 & 56.01 & -- & 41.36 & 63.05 & -- & 21.383 & 0.4575 & 0.6903 & 23.913 & 0.5627 & 0.5567 \\
 & INT & 41.90 & 89.05 & -- & 50.48 & 75.15 & -- & 71.52 & 92.68 & -- & 21.530 & 0.4602 & 0.6905 & 24.006 & 0.5631 & 0.5556 \\
 & EVOS & 44.66 & 86.80 & -- & 58.14 & 86.04 & -- & 68.87 & 93.68 & -- & 21.541 & 0.4605 & 0.6929 & 24.052 & 0.5629 & 0.5579 \\
 & E.S. & 30.27 & 64.61 & -- & 38.23 & 64.74 & -- & 46.90 & 70.98 & -- & 21.603 & 0.4595 & 0.6893 & 23.988 & 0.5670 & 0.5548 \\
 & NINT & 27.46 & 62.01 & -- & 33.93 & 62.65 & -- & 45.14 & 65.65 & -- & 21.582 & \textbf{0.4640} & 0.6896 & 24.019 & 0.5661 & 0.5501 \\
 & STaNS & \textbf{26.75} & \textbf{58.50} & -- & \textbf{26.34} & \textbf{51.83} & -- & \textbf{38.11} & \textbf{59.29} & -- & \textbf{21.799} & 0.4631 & \textbf{0.6825} & \textbf{24.421} & \textbf{0.5689} & \textbf{0.5332} \\
\midrule
FINER & Uniform & 6.55 & 27.73 & 75.45 & 7.17 & 15.38 & 43.90 & 18.07 & 25.89 & 57.19 & 28.836 & 0.7962 & 0.3379 & 31.660 & 0.8752 & 0.1968 \\
 & INT & 7.01 & 26.71 & 84.67 & 8.42 & 21.71 & 62.70 & 29.63 & 46.23 & 71.92 & 29.215 & 0.8089 & 0.3230 & 32.856 & 0.8881 & 0.1644 \\
 & EVOS & 6.65 & 24.54 & 70.49 & 7.90 & 18.35 & 55.81 & 25.07 & 39.29 & 65.34 & 30.066 & 0.8106 & 0.2991 & 33.056 & 0.8834 & 0.1556 \\
 & E.S. & 6.06 & 23.18 & 63.97 & 7.01 & 14.71 & 43.85 & 17.86 & 28.19 & 59.06 & 30.162 & 0.8118 & 0.2987 & 33.161 & 0.8840 & 0.1481 \\
 & NINT & 5.73 & 22.39 & 60.11 & 6.42 & 13.57 & 41.32 & 17.55 & 25.07 & 46.91 & 30.301 & 0.8194 & 0.2902 & 33.260 & 0.8879 & 0.1426 \\
 & STaNS & \textbf{5.33} & \textbf{20.25} & \textbf{54.82} & \textbf{5.97} & \textbf{12.90} & \textbf{38.31} & \textbf{14.09} & \textbf{20.13} & \textbf{40.66} & \textbf{30.637} & \textbf{0.8224} & \textbf{0.2758} & \textbf{33.477} & \textbf{0.8926} & \textbf{0.1398} \\
\midrule
WIRE & Uniform & 15.85 & 54.74 & 151.49 & 18.45 & 39.37 & 99.81 & 43.02 & 50.42 & 117.94 & 24.354 & 0.5359 & 0.5794 & 28.080 & 0.6057 & 0.4687 \\
 & INT & 23.75 & 67.21 & 198.07 & 27.41 & 55.28 & 133.78 & 75.65 & 88.17 & 156.25 & 24.505 & 0.5388 & 0.5733 & 28.186 & 0.6056 & 0.4642 \\
 & EVOS & 17.01 & 49.79 & 161.77 & 20.29 & 42.23 & 119.50 & 56.29 & 68.06 & 139.18 & 24.810 & 0.5390 & 0.5709 & 28.513 & 0.6047 & 0.4584 \\
 & E.S. & 13.71 & 42.35 & 137.39 & 17.70 & 36.88 & 95.41 & 40.36 & 47.76 & 120.83 & 24.986 & 0.5416 & 0.5683 & 28.790 & 0.6168 & 0.4577 \\
 & NINT & 11.98 & 41.44 & 129.35 & 17.00 & 35.12 & 94.45 & 38.71 & 44.60 & 115.82 & 25.055 & 0.5426 & \textbf{0.5651} & 28.904 & 0.6171 & 0.4534 \\
 & STaNS & \textbf{10.06} & \textbf{38.16} & \textbf{124.65} & \textbf{16.14} & \textbf{32.94} & \textbf{87.13} & \textbf{32.24} & \textbf{41.15} & \textbf{109.09} & \textbf{25.299} & \textbf{0.5445} & 0.5652 & \textbf{29.012} & \textbf{0.6179} & \textbf{0.4492} \\
\bottomrule
\multicolumn{17}{l}{{$\ast$ indicates the default setting in Table~1.}}
\end{tabular*}
\end{table}

We further evaluate the adaptability of STaNS across different INR backbones, including SIREN, PE-MLP~\citep{tancik2020fourier}, FINER~\citep{liu2024finer}, and WIRE~\citep{saragadam2023wire}.
Table~\ref{tab:inr_backbone} reports first-hit times at PSNR, SSIM, and LPIPS thresholds and reconstruction quality at the 500th and 1000th iterations.
STaNS consistently achieves the shortest first-hit times across all reachable quality thresholds and the best reconstruction quality in 22 of 24 fixed-iteration metrics.
In particular, STaNS reduces time-to-quality by up to $9.58\%$, $19.72\%$, and $16.71\%$ over the strongest competing sampler on PE-MLP, FINER, and WIRE, respectively.
On FINER, STaNS reaches LPIPS $=0.3$ in $14.09$ s, compared with $17.55$ s for NINT, while achieving the highest PSNR of $33.477$ dB at the 1000th iteration.
Notably, although PE-MLP exhibits slower convergence and several quality thresholds remain unreached within the training budget, STaNS still consistently achieves the fastest convergence at reachable thresholds and the best 1000th-iteration reconstruction quality.
These results demonstrate that STaNS remains effective across different INR parameterizations, beyond the SIREN architecture used in our primary experiments.

\clearpage

\subsection{TaN Sensitivity Component Ablations on SDF and Audio Fitting}

We further examine the contributions of target-neighborhood structure and reconstruction residuals on SDF and audio fitting using the \textit{w/o Jac.} and \textit{w/o Res.} variants, while keeping the remaining pipeline unchanged.
For scalar-output signals such as SDF and audio, the \textit{w/o Proj.} variant coincides with the default and is omitted.

Table~\ref{tab:sdf_abla} reports the ablation results on SDF fitting using \textit{Armadillo}, \textit{Lucy}, \textit{Happy Buddha}, and \textit{Dragon} from the Stanford 3D Scanning Repository. STaNS consistently achieves higher IoU and lower CHD than both variants across all time and iteration checkpoints. In particular, on Lucy at 10 seconds, STaNS reduces CHD by $6.36\%$ and $30.17\%$ compared with \textit{w/o Jac.} and \textit{w/o Res.}, respectively. On Armadillo at the 1000th iteration, STaNS achieves an IoU of $0.991$, compared with $0.985$ and $0.963$ for the two variants. These results suggest that geometric structure alone cannot adequately identify regions that remain underfitted, while residual-only sampling overlooks local geometric variations. Combining both components enables TaN sensitivity to better prioritize informative coordinates for accurate geometric reconstruction.

Table~\ref{tab:audio_abla} further reports the ablation results on audio fitting using the \textit{test-clean} split of LibriSpeech. STaNS achieves the best performance across all metrics and checkpoints. At the 500th iteration, removing the Jacobian and residual decreases SI-SNR from $2.811$ dB to $2.427$ dB and $1.283$ dB, respectively. At the same checkpoint, STaNS achieves $14.49\%$ and $17.21\%$ lower waveform MSE than the two variants, as reflected by its higher PSNR. These results further validate the effectiveness of combining static target-neighborhood structure with evolving reconstruction residuals across different signal modalities.

\begin{table}[!htbp]
\centering
\caption{TaN sensitivity component ablation results on SDF fitting across four shapes from the Stanford 3D Scanning Repository, reporting IoU and CHD at time and iteration checkpoints. CHD values are in $10^{-3}$ units.}
\label{tab:sdf_abla}
\scriptsize
\setlength{\tabcolsep}{1.5pt}
\begin{tabular*}{\linewidth}{@{\extracolsep{\fill}}llcccccccccccccccc@{}}
\toprule
Setting & Metric & \multicolumn{4}{c}{Armadillo} & \multicolumn{4}{c}{Lucy} & \multicolumn{4}{c}{Happy Buddha} & \multicolumn{4}{c}{Dragon} \\
\cmidrule(lr){3-6}\cmidrule(lr){7-10}\cmidrule(lr){11-14}\cmidrule(lr){15-18}
 & & 5s & 10s & 15s & 1k & 5s & 10s & 15s & 1k & 5s & 10s & 15s & 1k & 5s & 10s & 15s & 1k \\
\midrule
\multirow{2}{*}{Default} & IoU $\uparrow$& 0.959 & 0.970 & 0.973 & 0.991 & 0.810 & 0.850 & 0.860 & 0.879 & 0.919 & 0.932 & 0.941 & 0.948 & 0.942 & 0.956 & 0.961 & 0.973 \\
 & CHD$\downarrow$& 6.072 & 5.924 & 5.911 & 5.905 & 14.923 & 14.131 & 13.638 & 11.520 & 6.580 & 6.335 & 5.991 & 5.867 & 6.544 & 6.234 & 6.181 & 6.163 \\
\midrule
\multirow{2}{*}{\textit{w/o Jac.}} & IoU$\uparrow$ & 0.956 & 0.965 & 0.969 & 0.985 & 0.807 & 0.845 & 0.852 & 0.871 & 0.914 & 0.923 & 0.932 & 0.939 & 0.940 & 0.948 & 0.956 & 0.964 \\
\addlinespace[1pt]
 & CHD$\downarrow$ & 6.090 & 5.938 & 5.940 & 5.931 & 15.988 & 15.090 & 14.982 & 13.373 & 6.740 & 6.520 & 6.244 & 6.140 & 6.624 & 6.395 & 6.279 & 6.277 \\
\multirow{2}{*}{\textit{w/o Res.}} & IoU$\uparrow$ & 0.952 & 0.959 & 0.962 & 0.963 & 0.753 & 0.763 & 0.824 & 0.853 & 0.910 & 0.917 & 0.928 & 0.932 & 0.937 & 0.944 & 0.951 & 0.960 \\
 & CHD$\downarrow$ & 6.108 & 5.964 & 5.956 & 5.952 & 20.044 & 20.237 & 17.194 & 14.010 & 7.023 & 6.738 & 6.826 & 6.488 & 6.754 & 6.539 & 6.416 & 6.428 \\
\bottomrule
\end{tabular*}
\end{table}

\begin{table}[!htbp]
\centering
\caption{TaN sensitivity component ablation results on audio fitting using the LibriSpeech \textit{test-clean} split, averaged over 2,620 clips.}
\label{tab:audio_abla}
\scriptsize
\setlength{\tabcolsep}{1.5pt}
\begin{tabular*}{\linewidth}{@{\extracolsep{\fill}}lcccccccccccccccccccc@{}}
\toprule
Setting & \multicolumn{5}{c}{SI-SNR $\uparrow$} & \multicolumn{5}{c}{STOI $\uparrow$} & \multicolumn{5}{c}{PESQ $\uparrow$} & \multicolumn{5}{c}{PSNR $\uparrow$}\\
\cmidrule(lr){2-6}\cmidrule(lr){7-11}\cmidrule(lr){12-16}\cmidrule(lr){17-21}
 & \multirow{2}{*}{5~s} & \multirow{2}{*}{10~s} & \multirow{2}{*}{20~s} & 500$^\text{th}$ & 1k$^\text{th}$ & \multirow{2}{*}{5~s} & \multirow{2}{*}{10~s} & \multirow{2}{*}{20~s} & 500$^\text{th}$ & 1k$^\text{th}$ & \multirow{2}{*}{5~s} & \multirow{2}{*}{10~s} & \multirow{2}{*}{20~s} & 500$^\text{th}$ & 1k$^\text{th}$ &
 \multirow{2}{*}{5~s} & \multirow{2}{*}{10~s} & \multirow{2}{*}{20~s} & 500$^\text{th}$ & 1k$^\text{th}$\\
 & & & & Iter. & Iter. & & & & Iter. & Iter. & & & & Iter. & Iter. & & & & Iter. & Iter. \\
\midrule
Default & 7.927 &11.885 & 14.118 & 2.811 & 8.114 & 0.717 & 0.806 & 0.856 & 0.630 & 0.721 & 1.310 & 1.411 & 1.486 & 1.200 & 1.324 & 40.13 & 43.19 & 45.23 & 36.81 & 40.30\\
\midrule
\textit{w/o Jac.} & 7.857 & 11.472 & 14.020 & 2.427 & 7.815 & 0.708 & 0.800 & 0.844 & 0.616 & 0.709 & 1.254 & 1.280 & 1.299 & 1.184 & 1.254 & 40.06 & 42.91 & 45.10 & 36.13 & 40.05 \\
\textit{w/o Res.} & 6.577 & 11.027 & 13.784 & 1.283 & 6.797 & 0.694 & 0.787 & 0.840 & 0.602 & 0.696 & 1.245 & 1.276 & 1.294 & 1.182 & 1.247 & 39.25 & 42.46 & 44.91 & 35.99 & 39.37\\
\bottomrule
\end{tabular*}
\end{table}

\clearpage

\subsection{Analysis of Near-Cancellation in Residual--Jacobian Projection}
\label{app:cancel}

To further study TaN scoring, we examine cases where the reconstruction residual and the signal-local Jacobian both have large magnitudes, but their projected coupling is small.
Let $R_i=\|\mathbf r_i^t\|_2$, $G_i=\|J_{f^\star}(\mathbf x_i)^\top\|_2$, and $P_i=\|J_{f^\star}(\mathbf x_i)^\top\mathbf r_i^t\|_2$, so that the alignment ratio $P_i/(R_iG_i)$ lies in $[0,1]$.
We define near-cancellation pixels as those where $R_i$ and $G_i$ are both in their respective upper quartiles while $P_i/(R_iG_i)<0.05$, and track them during STaNS training on 24 Kodak images.

\begin{table}[!htbp]
\centering
\caption{Occurrence, error contribution, and sampling priority of residual--Jacobian projection near-cancellation on Kodak image fitting, averaged over 24 images. Higher percentiles indicate greater sampling priority.}
\label{tab:rgb_cancellation_detection}
\scriptsize
\setlength{\tabcolsep}{1.5pt}
\begin{tabular*}{\linewidth}{@{\extracolsep{\fill}}rcccccc@{}}
\toprule
\multirow{2}{*}{Iteration}
& \multicolumn{3}{c}{Occurrence and Error Contribution}
& \multicolumn{3}{c}{Sampling Priority (Percentile)} \\
\cmidrule(lr){2-4}\cmidrule(lr){5-7}
& All Pixels (\%)
& Upper-Quartile $R,G$ Pixels (\%)
& Squared-Error Share (\%)
& Projection Only
& Raw TaN Score
& Final Weight \\
\midrule
100    & 0.00745 & 0.05557 & 0.01632 & 40.68 & 64.67 & 81.33 \\
500    & 0.00544 & 0.04076 & 0.00896 & 40.18 & 62.70 & 81.03 \\
1,000  & 0.00775 & 0.06533 & 0.01502 & 37.49 & 60.72 & 83.70 \\
3,000  & 0.01104 & 0.12972 & 0.03106 & 37.47 & 61.75 & 88.81 \\
5,000  & 0.01348 & 0.19020 & 0.04111 & 35.90 & 60.72 & 89.40 \\
10,000 & 0.02150 & 0.37701 & 0.07147 & 37.39 & 61.33 & 92.49 \\
\bottomrule
\end{tabular*}
\end{table}

Table~\ref{tab:rgb_cancellation_detection} reports the occurrence and error share of near-cancellation pixels, together with their median percentile rank under the projection term $P_i$, the raw TaN score, and the final sampling weight.
Notably, at the 10,000th iteration, near-cancellation affects only $0.02150\%$ of pixels and $0.07147\%$ of the total squared error.
These pixels are also not deprived of samples, as their median rank rises from $37.39$ under the projection alone to $61.33$ under the raw TaN score and $92.49$ under the final sampling weight.
These results indicate that near-cancellation is rare and contributes little to overall reconstruction error, while residual modulation and EMA-smoothed sampling weights mitigate its impact on sampling priority.

\begin{table}[!htbp]
\centering
\caption{Quantitative comparison of STaNS and selective product variants on Kodak image fitting, averaged over 24 images.
The \textit{w/o Proj.} variant is included for comparison.}
\label{tab:selective_product_replacement}
\scriptsize
\setlength{\tabcolsep}{1.5pt}
\begin{tabular*}{\linewidth}{@{\extracolsep{\fill}}lccccccccccccccc@{}}
\toprule
\multirow{2}{*}{Setting}
& \multicolumn{3}{c}{Time to PSNR $\downarrow$}
& \multicolumn{3}{c}{Time to SSIM $\downarrow$}
& \multicolumn{3}{c}{Time to LPIPS $\downarrow$}
& \multicolumn{3}{c}{500$^\text{th}$ Iteration}
& \multicolumn{3}{c}{1000$^\text{th}$ Iteration} \\
\cmidrule(lr){2-4}
\cmidrule(lr){5-7}
\cmidrule(lr){8-10}
\cmidrule(lr){11-13}
\cmidrule(lr){14-16}
& 25 & 30 & 35
& 0.70 & 0.80 & 0.90
& 0.3 & 0.2 & 0.1
& PSNR$\uparrow$ & SSIM$\uparrow$ & LPIPS$\downarrow$
& PSNR$\uparrow$ & SSIM$\uparrow$ & LPIPS$\downarrow$ \\
\midrule
Default
& 4.81 & 18.44 & \textbf{54.19}
& 6.38 & \textbf{13.52} & \textbf{38.78}
& 14.48 & \textbf{21.96} & \textbf{45.67}
& \textbf{28.501} & \textbf{0.7580} & \textbf{0.3935}
& \textbf{32.054} & 0.8544 & \textbf{0.2199} \\
\textit{selective w/o Proj.}
& 4.81 & 18.44 & 54.27
& 6.38 & 13.61 & 39.19
& \textbf{14.46} & 22.32 & 46.03
& 28.500 & 0.7559 & 0.3957
& 32.050 & 0.8544 & 0.2212 \\
\midrule
\textit{w/o Proj.}
& 5.19 & 19.94 & 58.48
& 6.57 & 14.53 & 46.79
& 14.81 & 22.99 & 55.38
& 28.040 & 0.7449 & 0.4116
& 31.103 & 0.8343 & 0.2332 \\
\bottomrule
\end{tabular*}
\end{table}

To investigate whether increasing the priority of near-cancellation pixels improves reconstruction, we construct a \textit{selective w/o Proj.} variant that replaces the raw TaN score with $(R_i+\varepsilon)^{p-2}R_iG_i$ only for detected pixels, following the norm-product formulation of \textit{w/o Proj.} in Sec.~\ref{sec:sens}.
Table~\ref{tab:selective_product_replacement} compares the reconstruction performance of the three variants on Kodak image fitting.
Despite the increased sampling exposure, time-to-quality differences remain within $1.64\%$, with only marginal changes in reconstruction quality at the 500th and 1000th iterations.
In contrast, globally replacing the projection with a norm product (\textit{w/o Proj.}) leads to substantially worse performance.
These results indicate that selectively increasing the priority of near-cancellation pixels provides no consistent benefit, while preserving the directional coupling remains important for overall sampling effectiveness.

\end{document}